%% file: main.tex
\documentclass{article}
\pdfinfoomitdate=1 \pdftrailerid{} \pdfsuppressptexinfo=-1
\usepackage[T1]{fontenc}
\usepackage{microtype}
\usepackage{graphicx}
\usepackage{booktabs,array,longtable}
\usepackage{amsmath,amssymb}
\usepackage{hyperref}

\usepackage[preprint]{icml2027}
\hypersetup{pdftitle={Early Data Order Shifts Induction Attention Between Layers in Small Transformers},pdfauthor={Zexin Lin},pdfsubject={}}
\input{metrics}

\icmltitlerunning{Early Data Order Shifts Induction Attention Between Layers}

\begin{document}

\twocolumn[
\icmltitle{Early Data Order Shifts Induction Attention Between Layers in Small Transformers}
\begin{icmlauthorlist}
\icmlauthor{Zexin Lin}{njupt}
\end{icmlauthorlist}
\icmlaffiliation{njupt}{Nanjing University of Posts and Telecommunications, Nanjing, China}
\icmlcorrespondingauthor{Zexin Lin}{\mbox{oscar353012@gmail.com}}
\icmlkeywords{training dynamics, mechanistic interpretability, data order, induction heads}
\vskip 0.3in
]
\printAffiliationsAndNotice{}

\begin{abstract}
Training a transformer again can put its induction heads, which copy from context, in another layer, but a new seed usually changes both the initial weights and the data order.
We train small language models with fixed initial weights and batches, varying only batch order.
In a 4-layer model, reordering just the first 250 of 7{,}000 batches changes how induction attention, the attention behind this copying, divides between the last two layers almost as much as reordering all of them (root-mean-square difference in the last layer's share of \FixedPrefixRms{} against \FixedPrefixIndependentRms{}).
The change carries over to held-out text: removing the last layer's attention raises the loss more when the early order gives that layer more of this attention.
Once these batches are read the later order barely matters, although no head yet scores as an induction head.
At that point, copying the weights of one run into a second makes the second end near the first run's outcome.
In initializations with large order effects, an induction circuit written into two heads, stronger than any trained by then, shifts this attention toward the layer of its induction head.
Order still moves the outcome on a second corpus and in deeper models. In our 12-layer model the later order matters for longer and the computing environment also moves the outcome.
\end{abstract}
\section{Introduction}
\label{sec:intro}

\begin{figure*}[t]
\centering
\includegraphics[width=\textwidth]{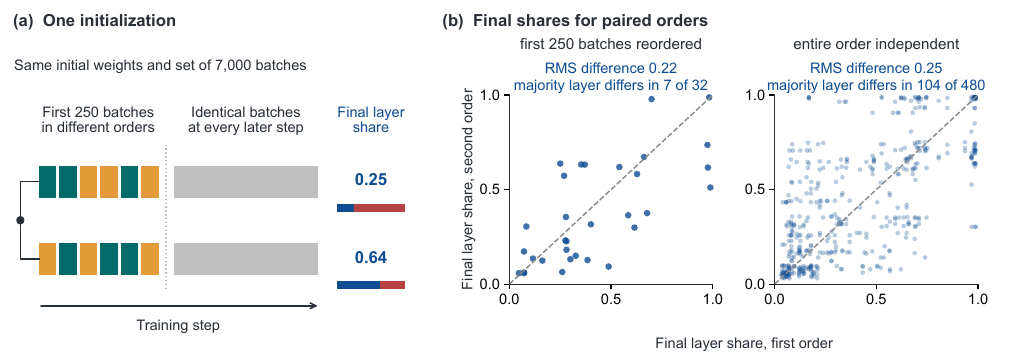}
\caption{\textbf{Reordering only the first 250 batches moves where induction attention ends up.} (a) Two runs of one initialization that differ only in the order of their first 250 batches: the pair with the largest gap among the \MajorityFlipShuffleCount{} of 32 in which different layers hold most of the induction attention. (b) Final layer shares of all 32 pairs and of \MajorityFlipIndependentPairs{} pairs with independent orders, with their root-mean-square difference and the number of pairs in which different layers hold most of the induction attention.}
\label{fig:design}
\end{figure*}

If two training runs of one model reach nearly the same loss, do they also compute in the same way?
Interpretability studies usually examine one trained model, so the answer decides whether a circuit found there describes the architecture and its training or only that one run.
We examine one circuit, the induction circuit, and one difference between runs, the order of the training data.
Reordering only the first 250 of 7{,}000 batches leaves the loss nearly unchanged, yet it can change which layer holds most of the circuit's attention and how much the loss rises when the attention of a layer is removed.

An induction head lets a language model copy from its context: in $\ldots A\,B \ldots A$, it attends from the second $A$ to $B$ \citep{olsson2022context}.
It relies on a previous-token head in an earlier layer, which attends from each token to the one before it and so marks $B$ as following $A$.
The two together form the induction circuit.
Across training runs, attention heads can differ in what they compute and induction circuits can occupy different layers \citep{bali2026quantifying,musat2026invariant}.
In one comparison each of three seeds changed the initial embeddings, the data order and the tokenizer at once, and no induction head had the same layer and head index in two runs \citep{fittschen2026}.
Because a new seed changes the initial weights and the data order together, a comparison across seeds cannot say which of the two moved the circuit.

Training is most sensitive early: when a network is copied during training and the copies continue under different batch orders, their final weights are joined by a straight path of low loss only if the copy is made after an early point \citep{frankle2020linear,fort2020deep}.
These studies compare weights, loss barriers, outputs and representations rather than identified circuits.
\citet{anonymous2026decided} find that outcomes which differ between training runs are fixed early: in their 6-layer language model every run forms an induction head in the same layer, and the initialization ``largely, but not entirely'' picks which head of that layer it is.
Their data-order seed also sets the content of each batch.

Our design complements theirs by also fixing the set of batches.
Here an \emph{initialization} fixes the initial weights and the set of batches a run reads.
Since an \emph{order} is a permutation of that set, runs of one initialization differ only in when they read each batch (Figure~\ref{fig:design}).
We score how strongly each head attends as an induction head and call the summed score of a layer its induction attention.
Because nearly all of it lies in the last two layers of our 4-layer model, we take as our outcome the \emph{layer share}, the last layer's fraction of the induction attention of these two layers.
We ask how far order alone moves this share, at which step it stops depending on the order, and how the runs differ at that step.

\begin{enumerate}
\item The order of the first 250 batches alone moves induction attention between layers.
Two runs that read the first 250 of 7{,}000 batches in different orders and the same batch at every later step end with layer shares \FixedPrefixRms{} apart in root mean square, nearly as far as fully independent orders.
In \MajorityFlipShuffleCount{} of 32 such pairs, a different layer holds most of the induction attention in the two runs.
In our main set of runs, order accounts for about one third of the variance of the final layer share, and the initial weights and the batch set for the rest (Section~\ref{sec:order}).
\item The early order changes what an ablation finds.
Removing the attention of the last layer costs more loss on held-out text after an early order that leads to a high layer share.
Without the ablation, reordering the same early batches barely changes that loss.
Runs with different layer shares also differ upstream: the more induction attention ends in the last layer (layer 3, counting from 0), the more that layer depends on the previous-token head of layer 2 rather than that of layer 1.
In eight initializations whose runs end far apart, a run given the first 250 batches of another run ends near that run's share and near its dependence.
Reordering a fixed set of first batches gave no clear answer for the dependence (Section~\ref{sec:mechanism}).
\item The difference between two orders is in the weights by step 250, before any head scores as an induction head.
A run that receives only the weights of another run of its initialization at that step, and keeps its own optimizer state, ends near that run's share, whereas Gaussian noise with the norm of the weight difference in each tensor barely moves it.
In initializations selected for large order effects, a constructed induction head written into layer 2 or layer 3 at that step, with the same previous-token head in layer 1, first weakens, then grows beyond its written strength and shifts the layer share toward its layer, although it starts far stronger than any head that training has produced by then (Section~\ref{sec:mechanism}).
\end{enumerate}
Order still moves the outcome on an English corpus and with 8 and 12 layers.
At 12 layers the later order matters for longer, and rerunning runs on another GPU model also moves their outcomes (Section~\ref{sec:scope}).
Studies of induction circuits that compare training runs of such models should therefore control or report the early batch order (Section~\ref{sec:discussion}).
\section{Setup}
\label{sec:setup}

Our main model, a decoder-only transformer language model with 4 layers of 8 heads and 9.3M parameters, is trained from scratch for 7{,}000 batches on the Chinese pretraining corpus of the MiniMind project (Appendix~\ref{app:details}).
Each batch holds 32 consecutive blocks of 385 tokens of the corpus, and training stops at step 7{,}000 of a 28{,}000-step schedule, before the learning rate decays from its peak.
Section~\ref{sec:scope} adds the English corpus FineWeb-Edu, an 8-layer model with \WideParamsMillions{}M parameters and a 12-layer model with the architecture of Pythia-160M (Table~\ref{tab:models} in Appendix~\ref{app:details}).
An \emph{initialization} fixes the initial weights and a set of 7{,}000 batches, and an \emph{order} permutes these batches whole.

We find induction heads with a version of the standard probe \citep{olsson2022context}, in which each sequence repeats a string of random tokens once (Appendix~\ref{app:details}).
The induction score of a head is its mean attention from a token in the second copy to the token that followed it in the first copy, and the induction attention of a layer is the summed score of its heads.
The \emph{previous-token score} of a head is its mean attention from each token of these sequences to the token before it.
We call a head an induction head once its induction score reaches 0.3, a \emph{formation threshold} that we fix by convention.
With layers numbered from 0, layers 2 and 3 hold \LateMassMainPct\% of the induction attention at the end of training on the main corpus.
Our outcome is therefore the \emph{layer share}, layer 3's induction attention divided by that of layers 2 and 3 together, which runs from 0 (all in layer 2) to 1 (all in layer 3).
The \emph{final} share uses scores averaged over the five probe readouts from step 6{,}000 to step 7{,}000.
The layer share tracks two functional measures of how the two layers divide the copying.
For the \emph{loss-increase share} we replace the attention output of layer 2 or of layer 3 by its mean and take layer 3's fraction of the two rises in loss on repeated tokens. The \emph{direct-logit share} is layer 3's fraction of what the attention of the two layers adds directly to the logit of the correct token.
Within initializations of the functional set (Table~\ref{tab:sets}), the layer share correlates with them at $r=\FunctionalSetAblRShort$ and $r=\FunctionalSetDlaRShort$.
The layer with the larger share is not always the one whose removal costs more (Section~\ref{sec:mechanism}).
In the functional set, layer 3's share under a second probe in which the position of the match varies follows the layer share closely, which argues against a share produced by heads that attend to a fixed offset (Appendix~\ref{app:content-probe}).

\begin{figure*}[t]
\centering
\includegraphics[width=\textwidth]{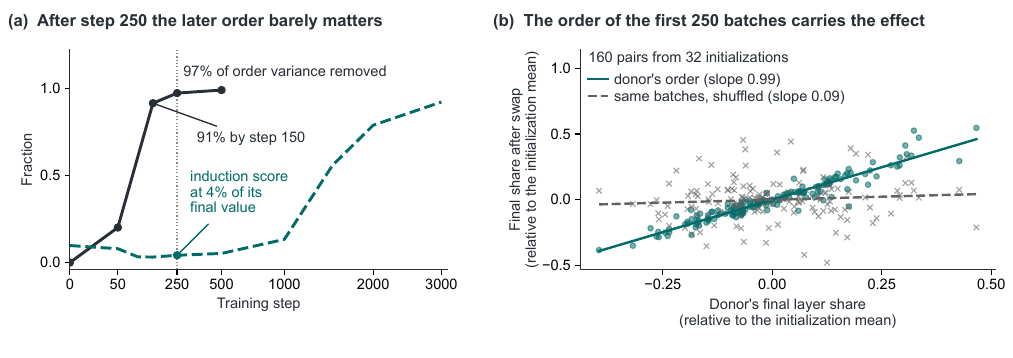}
\caption{\textbf{The outcome follows the order of the first 250 batches and barely depends on the order after them.} (a) Order variance removed when runs of the main set share their first $t$ steps (solid, forks at steps 50, 150, 250 and 500), with the summed induction score of layers 2 and 3 over its final value (dashed, median). The step axis is compressed after step 500. (b) Final share of a run given a donor's first 250 batches against the donor's final share, each relative to its mean over the five donors of the initialization.}
\label{fig:window}
\end{figure*}

\begin{table}[t]
\caption{Sets of 4-layer runs. A run is one order of one initialization. The first three sets have the same design and disjoint initializations. The screened initializations were selected by their outcomes; those of the other sets were not.}
\label{tab:sets}
\centering
\small
\begin{tabular}{@{}l@{\hspace{6pt}}l@{\hspace{6pt}}>{\raggedright\arraybackslash}p{3.9cm}@{}}
\toprule
Set & Init.\ $\times$ orders & Used for \\
\midrule
Main & 32 $\times$ 6 & forks, share of variance due to order \\
Transfer & 32 $\times$ 6 & reordering and swapping the first 250 batches, weight exchange \\
Functional & 32 $\times$ 6 & previous-token heads, function \\
Screened & 24 $\times$ 8 & exchanges of parts of the state, written heads, ablations (\ScreenedInits{} of the 24) \\
Second corpus & 16 $\times$ 8 & FineWeb-Edu \\
\bottomrule
\end{tabular}
\end{table}

\begin{table}[t]
\caption{Interventions on 4-layer runs. The runs compared share their initial weights and their set of batches. The \emph{donor} is the run whose batches or weights are copied and the \emph{recipient} the run that receives them.}
\label{tab:interventions}
\centering
\small
\begin{tabular}{@{}>{\raggedright}p{2.05cm}@{\hspace{6pt}}>{\raggedright\arraybackslash}p{5.75cm}@{}}
\toprule
Intervention & What differs between the runs compared \tabularnewline
\midrule
Early reorder & The order of the first 250 batches. Both runs read the same batch at every later step. \tabularnewline
Fork at step $t$ & The order of the batches after step $t$. The runs share the full training state at step $t$. \tabularnewline
Prefix swap & A new run from the initial weights reads the donor's first 250 batches, in the donor's order or shuffled, and then the recipient's later batches. In the default, \emph{set-preserving} form these are rearranged so that every batch is still read once. A \emph{plain} swap leaves them in place and reads some batches twice. \tabularnewline
State exchange & At step 250 the recipient receives the donor's weights, the donor's Adam moments (the optimizer's running averages of the gradient and its square), or both, and continues in its own batch order. \tabularnewline
Written head & At step 250 constructed matrices are added to the weights of two heads: an induction head in layer 2 or layer 3 and a previous-token head in layer 1. \tabularnewline
\bottomrule
\end{tabular}
\end{table}

Table~\ref{tab:sets} lists the sets of 4-layer runs and Table~\ref{tab:interventions} the interventions we apply to them.
For experiments that need two runs of one initialization that end far apart, we trained further initializations and kept those whose layer share varies most across orders, the \emph{screened} initializations.
Of these, \ScreenedInits{} were trained on one machine, and their runs are the \emph{screened cohort} (Appendix~\ref{app:details}).
Unless marked otherwise, intervals are 95\% percentile intervals from 10{,}000 bootstrap draws that resample whole initializations; Appendix~\ref{app:estimates} lists the runs behind each estimate.

\section{Early order alone shifts induction attention between layers}
\label{sec:order}
\label{sec:early}

\begin{figure*}[t]
\centering
\includegraphics[width=\textwidth]{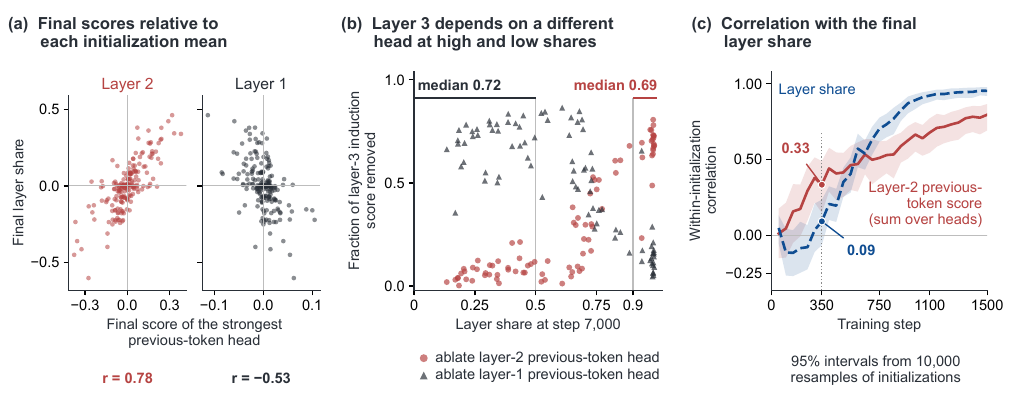}
\caption{\textbf{Layer 3 depends on a different previous-token head in runs with a high and with a low layer share.} (a) Final layer share against the score of the strongest previous-token head of each layer, relative to initialization means (functional set). (b) Fraction of the layer-3 induction score removed by ablating that head (a total effect, which may pass through other heads), against the layer share at step 7{,}000 (\ScreenedMovementModels{} screened-cohort models with a layer-3 score of at least 0.3; medians as in Table~\ref{tab:ablation}). (c) Correlation of the final share with the layer share at step $t$ and with the summed previous-token score of layer 2 at step $t$, within initializations (functional set).}
\label{fig:pt}
\end{figure*}

Reordering just the first 250 batches moves the final layer share almost as far as changing the order of all 7{,}000 (Figure~\ref{fig:design}).
For each of the 32 initializations of the transfer set, two new runs read the first 250 batches of one of its runs in two random orders and the same batch at every later step (Appendix~\ref{app:details}).
The final shares of these pairs differ by \FixedPrefixRms{} in root mean square, against \FixedPrefixIndependentRms{} for pairs of runs of the same initializations that read all batches in independent orders, a ratio of \PrefixRatioValue{} \PrefixRatioCI{}.
The induction heads differ as well: in most of the reordered pairs the two runs have different numbers of induction heads in layer 2 or layer 3 (Appendix~\ref{app:head-role}).
Numerical noise is far smaller: runs of screened initializations repeated on another GPU model with the order unchanged moved their final shares by only \SecondGpuRms{} in root mean square.
The effect remains when every batch holds randomly drawn blocks instead of consecutive ones: trained again in this way, the 32 pairs differ by \RandomBatchAllRms{}, \RandomBatchAllRatio{} \RandomBatchAllRatioCI{} times their difference with consecutive batches (Appendix~\ref{app:details}).

After step 250 the order of the remaining batches barely matters, although no head scores as an induction head yet (Figure~\ref{fig:window}a).
Following \citet{frankle2020linear}, we fork a run by copying its full training state at step $t$ and continuing each of six copies with an independent permutation of the remaining batches.
Copies forked at step 250 share which batches come first and the order of these batches. Sharing these steps removes \MainSetFracPct\% of the variance of the final share across orders.
The dependence on the later order fades gradually rather than at a sharp boundary.
Other interventions still move the share after step 250: learning rates rescaled in opposite ways in layers 2 and 3 over the next 250 steps separate the final shares, in the same direction in every initialization tested (Appendix~\ref{app:moved}).
At step 250 the summed induction score of layers 2 and 3 is \EarlyTwoFiftyPct\% of its final value, and the strongest head anywhere in the model has a median score of \TopHeadEarlyTwoFiftyMedian{} over the runs of the main set, as at initialization, and at most \TopHeadEarlyTwoFiftyMax{} (Appendix~\ref{app:head-role}).
Together with Figure~\ref{fig:design}, which varies only the order of the first 250 batches, the forks place most of the order effect in these batches.

The order within the first 250 batches matters even when the set of these batches is held fixed (Figure~\ref{fig:window}b).
Each initialization of the transfer set has one recipient and five donors.
For each donor we train two prefix-swap runs from the shared initial weights (Table~\ref{tab:interventions}).
One reads the donor's first 250 batches in the donor's order, which makes it a fork of the donor at step 250, and the other reads the same 250 batches shuffled.
Both then read one common sequence of later batches in which every remaining batch occurs once: if the recipient reads batches $(1,2,3,4,5,6)$ and the donor's first two are $(5,3)$, both continue with $(1,4,2,6)$ (Appendix~\ref{app:details}).
When the batches keep the donor's order, the prefix-swap runs differ in their final shares almost as much as their donors do: within initializations, the final share of the prefix-swap run has a slope of \FixedPrefixSlopeR{} on the donor's final share.
When they are shuffled, the slope is \FixedPrefixSlopeS{}.

Order is one of two sources of variation: in the main set it accounts for a fraction \MainOrderFraction{} of the variance of the final share, and the rest lies between initializations, which combine initial weights and batch sets.

\section{What the early order changes}
\label{sec:mechanism}

\begin{figure*}[t]
\centering
\includegraphics[width=\textwidth]{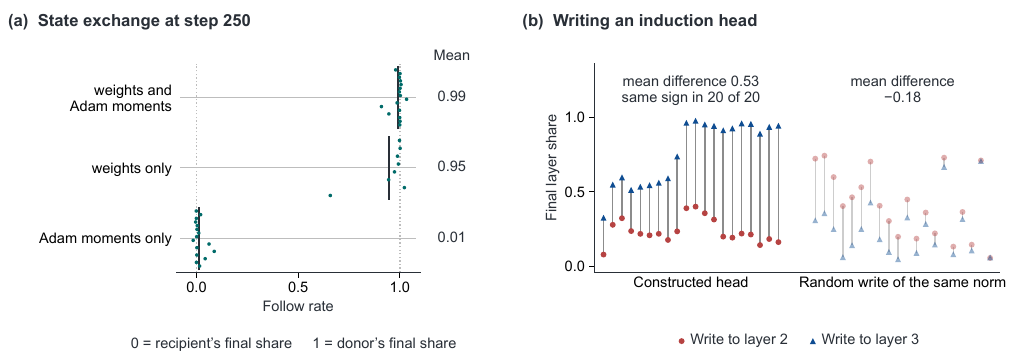}
\caption{\textbf{By step 250 the weights carry the difference between two orders, and a written head shifts the share toward its layer.} (a) Follow rate, the fraction of the gap between the two final shares that the recipient closes, when part of the training state at step 250 is copied between two runs of one screened initialization that end with most of their induction attention in different layers. Each dot is one donor--recipient direction of a pair and bars are means. The weights-only row uses \WeightsOnlySecondPairs{} other pairs. (b) Final layer share of \WrittenWriteStates{} states after a constructed induction head, or a random write of the same norm, is written into layer 2 or layer 3 at step 250. Every write also adds the same previous-token head to layer 1.}
\label{fig:interventions}
\end{figure*}

\begin{table}[t]
\caption{Rise in held-out loss, in nats, when the attention of layer 3 is set to zero: the rise in the run that read the first 250 batches of the high-share donor minus the rise in the run that read those of the low-share donor, averaged over \HeldoutInits{} initializations. The lower rows give how far this gap falls when the batches are shuffled (the first row minus the second), also for the \HeldoutSeenPct\% of targets that occurred earlier in the context, for the other targets, and for ablations of only the induction heads of layer 3 or only its other heads. Over the \HeldoutRuns{} final models the loss averages \HeldoutBaseLoss{} nats and the ablation raises it by \HeldoutMeanRise{}.}
\label{tab:heldout}
\centering
\small
\begin{tabular}{@{}lc@{}}
\toprule
First 250 batches read & High-share minus low-share \\
\midrule
in the donor's order & \HeldoutOrderedGap{} \HeldoutOrderedGapCI{} \\
shuffled & \HeldoutShuffledGap{} \HeldoutShuffledGapCI{} \\
\midrule
ordered minus shuffled & \HeldoutAblCost{} \HeldoutAblCostci{} \\
\quad on targets seen earlier & \HeldoutAblSeen{} \HeldoutAblSeenci{} \\
\quad on other targets & \HeldoutAblUnseenLthree{} \HeldoutAblUnseenLthreeci{} \\
\quad induction heads only & \HeldoutHeadsInduction{} \HeldoutHeadsInductionCI{} \\
\quad other heads only & \HeldoutHeadsRest{} \HeldoutHeadsRestCI{} \\
\bottomrule
\end{tabular}
\end{table}

\begin{table}[t]
\caption{Pairs of runs that differ only in the order of their first 250 batches: number of pairs with each property. All rows but the second count the \ReorderFunctionPairs{} pairs behind Table~\ref{tab:heldout}, whose donors were chosen by outcome. The second row counts the pairs of Figure~\ref{fig:design}b, whose donors were not. The rows below it are measured on repeated random tokens.}
\label{tab:pairs}
\centering
\small
\begin{tabular}{@{}>{\raggedright}p{6.2cm}@{\hspace{6pt}}r@{}}
\toprule
Property of the pair & Pairs \tabularnewline
\midrule
The run with the larger layer share has the larger rise in held-out loss under the ablation & \HeldoutPairSame{} of \ReorderFunctionPairs{} \tabularnewline
\quad the same in the pairs of Figure~\ref{fig:design}b & \UnselectedSame{} of \UnselectedPairs{} \tabularnewline
Both functional shares differ in the direction of the layer share, among the pairs whose layer shares at step 7{,}000 differ by at least 0.1 & \ReorderLossLargePairs{} of \ReorderLossLargePairs{} \tabularnewline
A different layer holds most of the induction attention & \ReorderAttentionCrossing{} of \ReorderFunctionPairs{} \tabularnewline
\quad and a different layer adds more to the logit & \ReorderLogitBoth{} of \ReorderAttentionCrossing{} \tabularnewline
\quad and a different layer costs more loss & \ReorderLossBoth{} of \ReorderAttentionCrossing{} \tabularnewline
\bottomrule
\end{tabular}
\end{table}

\paragraph{Does the early order change what the model relies on?}
The early order changes what an ablation of a layer finds on held-out text.
In each final model we set the output of layer 3's attention to zero and measure how much the loss on held-out blocks of the corpus rises (Table~\ref{tab:ablations} in Appendix~\ref{app:details} compares our ablations).
The \UnselectedPairs{} pairs of Figure~\ref{fig:design}b that reorder only the first 250 batches were trained again for the ablation; the held-out losses of the two runs of a pair differ by \UnselectedCleanDiff{} nats on average. Under the ablation the loss rises more in the run with the larger final share in \UnselectedSame{} of them, by \UnselectedSlope{} \UnselectedSlopeCI{} nats per unit of share (Table~\ref{tab:pairs}, second row; Appendix~\ref{app:function}).
A second experiment compares the order of the early batches with their content (Table~\ref{tab:heldout}).
For each of \HeldoutInits{} initializations of the transfer set we trained four prefix-swap runs of Section~\ref{sec:order} again: the first 250 batches are those of the donor with the highest or with the lowest final share, read in the donor's order or shuffled.
When the batches keep the donor's order, the loss rises more after the high-share donor's batches than after the low-share donor's (first row; the caption gives the mean rise for scale).
When the same batches are shuffled, this gap is no longer distinguishable from zero.
The fall of the gap lies in the targets that occurred earlier in the context, and a fall remains when only the induction heads of layer 3 are ablated (lower rows; Appendix~\ref{app:function}).

The ordered and the shuffled run of a donor also differ only in the order of their first 250 batches; these \ReorderFunctionPairs{} pairs, whose donors were chosen by outcome, show the same relation (Table~\ref{tab:pairs}).
Whether the share also tells which layer does the copying is tested on repeated random tokens: for each run of a pair we ask which layer holds most of the induction attention, which adds more to the logit of the correct token (direct-logit share), and which costs more loss when its attention is replaced by its mean (loss-increase share).
Wherever the layer shares of the two final models (step 7{,}000) differ by at least 0.1, both functional shares differ in the same direction.
Of the pairs in which a different layer holds most of the attention, about half also differ in the layer that adds more to the logit, and about half in the layer that costs more loss.
Where layer 3 holds nearly all of the induction attention, replacing layer 2's attention is still costly, as expected if layer 3 depends on a previous-token head in layer 2 (Appendix~\ref{app:function}).

\paragraph{Which earlier computation does layer 3 depend on?}
An induction head finds its target through the output of a previous-token head \citep{olsson2022context}.
Runs with different layer shares differ in this stage (Figure~\ref{fig:pt}a): within initializations of the functional set, the final layer share rises with the score of the strongest previous-token head of layer 2 and falls with that of layer 1.
An induction head in layer 2 can use only previous-token heads below it, whereas one in layer 3 can also use those of layer 2.

\begin{table}[t]
\caption{Median fraction of the layer-3 induction score lost when one head is ablated, in final models of the screened cohort with a layer-3 score of at least 0.3, grouped by layer share at step 7{,}000. The ablated head is the strongest previous-token head of its layer. Appendix~\ref{app:ablation} gives intervals, control heads and the functional set.}
\label{tab:ablation}
\centering
\small
\begin{tabular}{@{}lcc@{}}
\toprule
 & \multicolumn{2}{c}{Ablated head in} \\
Layer share & layer 2 & layer 1 \\
\midrule
at least 0.9 (\ScreenedHighModels{} models) & \ScreenedHighPtwoShort{} & \GridScreenedHighPoneShort{} \\
at most 0.5 (\ScreenedLowModels{} models) & \GridScreenedLowPtwoShort{} & \ScreenedLowPoneShort{} \\
\bottomrule
\end{tabular}
\end{table}

The previous-token head that layer 3 depends on is a different one at high and at low layer shares (Figure~\ref{fig:pt}b, Table~\ref{tab:ablation}).
We ablate one head by replacing its output with its mean over all positions of the probe sequences and measure $\rho$, the fraction of layer 3's summed induction score that this removes (Table~\ref{tab:ablations}).
Since $\rho$ divides by this sum, the comparisons across models in this paragraph use the final models in which the induction scores of layer 3 sum to at least 0.3.
In the models of the screened cohort where layer 3 holds nearly all of the induction score, ablating the strongest previous-token head of layer 2 removes most of layer 3's induction score and ablating that of layer 1 removes little.
Where layer 3 holds at most half, the pattern reverses.
We summarize a model by $z$, $\rho$ for the layer-2 head minus $\rho$ for the layer-1 head, which is positive when layer 3 depends more on the layer-2 head.
Within initializations, $z$ correlates with the share at $r=\ScreenedMovement$ in the screened cohort and at $r=\UnscreenedMovement$ in the functional set, which was not screened.
These fractions are total effects: in low-share models the layer-1 head may act on layer 3 through the induction heads of layer 2 (Appendix~\ref{app:ablation}).

A prefix swap moves this dependence together with the share.
In eight initializations of the main set whose highest and lowest final shares lie far apart, we trained the run with the highest share and the run with the lowest again from the initial weights, each with the other's first 250 batches.
Under the set-preserving swap, the recipient's $z$ follows the donor's: over both directions of the eight pairs, the recipient closes \SwapUpstreamKeepAllMean{} of the gap in $z$ to the donor on average, and the slope of the recipient's change on that gap, pooled so that large gaps weigh more, is \SwapUpstreamKeepPooledShort{} (Appendix~\ref{app:ablation}).
Such a swap changes which batches come first as well as their order, and whether reordering a fixed set of first batches moves $z$ remains open: in only \ReorderStrongInits{} initializations of the held-out ablation do all four runs reach a summed layer-3 score of 0.3 (Appendix~\ref{app:ablation}).

\paragraph{What has changed by step 250?}
The previous-token heads give a weak signal of the eventual outcome at a step where we detect none in the induction scores (Figure~\ref{fig:pt}c).
Within initializations of the functional set, the summed previous-token score of layer 2 at step 350 correlates with the final share at $r = \EarlyThreeFiftyPrevSum$, whereas the layer share at that step shows no detectable correlation with it; the same holds at step 250, and with the strongest head of each layer in place of the sums (Appendix~\ref{app:head-role}).
From about step 600 on the layer share is the stronger of the two.

By step 250 the difference between two orders is in the weights.
In every initialization of the transfer set, a recipient run received the weights of a donor run at step 250 and continued with its own optimizer state and batch order.
In root mean square, its final share then lies \WeightSwapLateRmsToDonorShort{} from the donor's, down from \WeightDonorGapRmsShort{} without the replacement, whereas Gaussian noise of the same norm in each weight tensor leaves the distance almost unchanged (Appendix~\ref{app:interventions}).
To see which part of the training state carries the difference, we exchanged parts of the state between the two runs of a pair, in screened initializations whose two runs end with most of their induction attention in different layers (Figure~\ref{fig:interventions}a).
The \emph{follow rate} is the fraction of the gap between the two final shares that the recipient closes.
Copying the Adam moments alone leaves the recipient near its own outcome, whereas copying the weights, with or without the moments, takes it to the donor's.
No subset of components that we tested carries nearly all of the difference in every pair.
Five of them, the attention of layers 1 and 2 and the feed-forward blocks of layers 0 to 2, were chosen on two pairs, where their follow rate was near 1, and in four other pairs they reached about half the follow rate of all weights (Appendix~\ref{app:interventions}).

\paragraph{Can a written head move the share?}
An induction head written into the weights at step 250, together with a previous-token head in layer 1, grows past the formation threshold and shifts the layer share toward its layer (Figure~\ref{fig:interventions}b).
From a training state at step 250 we construct matrices and add them to the weights of two of its heads. A head of layer 1 writes at each position a representation of the preceding token, and a randomly chosen head of layer 2 or of layer 3 attends to the positions where this representation matches the current token (Appendix~\ref{app:details}).
In \WrittenWriteStates{} states from screened initializations, the written heads score below the formation threshold directly after the write but about ten times the strongest head of a typical unedited run at that step. Their scores fall at first, and all exceed the threshold by step 1{,}000.
The final share is higher after the write into layer 3 than after the write into layer 2 in every state, whereas with random writes of the same norms the difference has the opposite sign.
Among the heads of layers 2 and 3 that receive neither write, the share does not rise on average, so the shift comes mainly from the written head itself (Appendix~\ref{app:written}).

\section{How far the result holds}
\label{sec:scope}

In the 8-layer and 12-layer models we measure the outcome by the \emph{centroid layer}, the mean layer index with each layer weighted by the summed induction scores of its heads, from layer 1 up in the 8-layer model (Appendix~\ref{app:details}).

\begin{table}[t]
\caption{Order effects in each setting. Order SD is the standard deviation of the outcome across the orders of an initialization, pooled over initializations (layer share at 4 layers, centroid layer at 8 and 12). Order fraction is the fraction of outcome variance due to order. The 12-layer initializations share one batch set, so their fraction leaves out differences between batch sets and is not comparable with the 4-layer fractions. The last column gives the order variance removed when runs share their first steps. ``Standard'' is the 12-layer row above. The two entries of the 8-layer row come from different initializations.}
\label{tab:scope}
\centering
\small
\setlength{\tabcolsep}{4pt}
\begin{tabular}{@{}>{\raggedright}p{2.0cm}>{\raggedright}p{1.6cm}>{\raggedright}p{1.2cm}>{\raggedright\arraybackslash}p{2.3cm}@{}}
\toprule
Setting & Order SD & Order fraction & Removed by shared steps \tabularnewline
\midrule
4 layers, main corpus & \MainSetSD{} & \MainOrderFraction{} & \MainSetFracPct{}\% by step 250 \tabularnewline
4 layers, FineWeb-Edu & \EnglishOrderSD{} & \EnglishOrderFraction{} & --- \tabularnewline
8 layers, main corpus & \EightSwapSD{} & --- & \EightForkRemovedPct{}\% \EightForkRemovedPctCI{} by step 250 \tabularnewline
12 layers, FineWeb-Edu & \TwelveOrderSDShort{} & \TwelveOrderFraction{} & \TwelveFixedtwofiftyPct{}\% by step 250, \TwelveFixedthousandPct{}\% by step 1{,}000 \tabularnewline
12 layers, batches 16$\times$ larger & \TwelveBatchSDShort{} (\TwelveBatchRatioShort{} of standard) & --- & --- \tabularnewline
12 layers, to step 28{,}000 & \TwelveLongOrderSDTwentyEightThousandShort{} (\TwelveLongRho{} of standard) & --- & --- \tabularnewline
\bottomrule
\end{tabular}
\end{table}

\paragraph{A second corpus and an 8-layer model.}
Order still spreads the outcome of the 4-layer model on FineWeb-Edu and of an 8-layer model on the main corpus (Table~\ref{tab:scope}).
In each setting we took eight initializations with two runs that end far apart and applied the plain prefix swap of Table~\ref{tab:interventions} to each pair.
On average the recipient closed a fraction \SecondCorpusEarly{} of the gap to the donor in the layer share on FineWeb-Edu and \EightSwapEarly{} in the centroid layer of the 8-layer model, where it ended slightly past the donor (Appendix~\ref{app:other-models}).
Without a shuffled control, these swaps do not separate the order of the early batches from their content.

\paragraph{A 12-layer model.}
In a model with the architecture and initialization scheme of Pythia-160M \citep{biderman2023pythia}, trained on FineWeb-Edu, order still moves the centroid layer, also when only heads above the formation threshold are counted (Appendix~\ref{app:prefix-depth}), and the later order matters for longer.
Sharing the first 250 steps removes a smaller part of the order variance than in the 4-layer model, and sharing the first 1{,}000 removes nearly all of it (Table~\ref{tab:scope}).
The order within the early batches appears to matter here too: when eight pairs of runs with distant outcomes exchanged their first 1{,}000 batches, shuffling these batches weakened the transfer on both GPU models, with intervals too wide to size the effect (Appendix~\ref{app:prefix-depth}).

In the 12-layer model the computing environment, here the GPU model with its driver and libraries, which we did not separate, is a second source of variation.
We trained 16 runs on an NVIDIA L4 and again on an RTX 4090 D, with initialization, batches, order and PyTorch version unchanged.
Their final centroids on the two devices differ by \TwelveSwapCardRatioShort{} times the root-mean-square gap between two independent orders. These runs had been chosen for their distant outcomes, so the ratio need not hold for a typical run.
On a second machine with an RTX 4090 D, in contrast, the same runs gave identical probe readouts (Appendix~\ref{app:prefix-depth}).

\paragraph{Larger batches, longer training and public checkpoints.}
With larger batches and with longer training the estimated order effect is smaller but remains (Table~\ref{tab:scope}). The larger-batch runs also read more tokens in fewer updates, so they do not isolate the batch size.
For the runs trained to step 28{,}000, the interval of the ratio to the standard order SD reaches one (Appendix~\ref{app:prefix-depth}).
The \PublicDataOrderRuns{} public Pythia-160M runs that share an initialization and differ in data seed \citep{vanderwal2025polypythias} spread the centroid by \PublicDataOrderSDShort{} layers under our probe, against \TwelveOrderSDShort{} in our runs.
They differ from ours in corpus, training length, batch size and a data seed that also changes the sequences, so we cannot say which difference makes their spread smaller.

\section{Related Work}
\label{sec:related}

\paragraph{Early instability and linear mode connectivity.}
Perturbing a single weight early in training can separate two trajectories \citep{altintas2025butterfly}.
We copy the training state as the studies of linear mode connectivity do \citep{frankle2020linear,fort2020deep} but hold the initial weights and the batch set fixed and record where an identified circuit forms.

\paragraph{Competing pathways.}
When one of two pathways of a deep linear network is blocked early, the other learns all the features \citep{kleinman2024critical}.
In multi-head attention trained on in-context linear regression, a head that leads at initialization keeps its lead \citep{chen2024unveiling}.
By clamping subsets of activations throughout training on synthetic data, \citet{singh2024needs} identify three subcircuits that interact to drive the formation of induction heads.
Suppressing the lag-one convolution channel early in the training of a hybrid model leads to a deeper induction circuit in some runs \citep{cheng2026token}.
Removing the training samples with the highest influence on an induction head delays its emergence, and repeating them speeds it up \citep{chen2026mechanistic}.

\paragraph{Where circuits form across runs.}
In a recent study of a 4-layer model trained on FineWeb-Edu, data order alone moves the step at which induction appears within one initialization \citep{anonymous2026predicting}.
\citet{anonymous2026decided} find in several testbeds that outcomes which differ between runs are fixed early and that readouts of the task itself show the outcome by the time it is fixed (Section~\ref{sec:intro} states how our design differs).
Our layer share at step 250 shows no detectable correlation with the final share, and we did not test which difference in model, outcome or readout explains this.

\paragraph{Interventions between runs.}
Earlier exchanges between runs combined weight norms from one run with directions from another \citep{khanh2026chimera} or transplanted the first optimizer moment alone \citep{xu2026stored}.
In our runs the weights at step 250 carry the outcome and the Adam moments alone do not.
An induction circuit written by hand into a randomly initialized model, where it scores high on the induction probe before any training, fixes where later training builds its induction heads \citep{fittschen2026}.
Our written head is weaker, with a score below our formation threshold directly after the write, and it still shifts the layer share toward its layer (Section~\ref{sec:mechanism}).
\section{Discussion and Limitations}
\label{sec:discussion}

In our 4-layer model on the main corpus, the order of the first 250 batches shifts how the final induction attention divides between the last two layers and changes what an ablation of the last layer costs on held-out text.
When the layer that holds most of this attention changes, the layer whose removal costs more loss on repeated random tokens changes in only about half of the pairs.
Runs with different divisions also differ in which previous-token head layer 3 depends on.
A description of this circuit from one trained model thus reflects the order of its first batches and its initialization.

Studies that compare training methods by the induction circuits of such models should therefore hold the early batch order fixed or report it, and studies that ask whether a circuit recurs across training runs should vary it. In the 12-layer model the same holds for the computing environment.
In the 4-layer model the induction probe showed no induction head by the time the later order had almost stopped mattering, so we suggest also measuring the parts of the circuit that form earlier, such as the previous-token heads.

\label{sec:limitations}
Our tests cover induction circuits in models of at most 12 layers.
With batches of randomly drawn blocks we tested only the reordering of the first 250 batches. The 4-layer runs stop before the learning rate decays, and we did not test the full schedule in this model.
Except in the 12-layer set, we did not separate the initial weights from the set of batches.

The first 250 steps are sensitive to more than the batch order, for example to learning rates changed for single layers (Appendix~\ref{app:moved}), and whether the order is special among perturbations of these steps is open.
A control that shuffles a fixed set of early batches gave a clear answer only in the 4-layer model on the main corpus. There it did so for the layer share and the held-out ablation, but not for the dependence on previous-token heads.
The swaps on the second corpus and in the 8-layer model have no such control, and in the 12-layer model its intervals are too wide to size the effect.

The exchanges of Adam moments and the written heads use initializations screened for large order effects.
We do not know how the early order gives one layer its lead, nor why the later order matters so little after step 250 (Appendix~\ref{app:moved}).
The written head starts far above any head trained by step 250: a head of that strength can tip the layer share, and whether training tips it in this way is open.
As early signals we compared only the sum over the heads of a layer and its strongest head, with similar results (Appendix~\ref{app:head-role}); six runs per initialization are too few to test whether all heads together predict the final share earlier.
\clearpage
\section*{Impact Statement}
An interpretability study of a language model may identify a particular layer as carrying out a computation. Our results show that changing the order of the same training batches can change how the attention of a copying circuit is divided between layers and what the ablation of one layer finds. Repeating such a study across training runs would reveal which conclusions about a circuit depend on that order.

\section*{AI Disclosure Statement}
The authors used generative AI tools (Claude by Anthropic, Codex by OpenAI, and Gemini by Google) throughout this work: to discuss hypotheses, design experiments, debug code, analyze results, search the literature, and revise the text. All AI-assisted outputs were reviewed and verified by the authors, who read them and ran the code and the analyses themselves. The authors made all decisions and take full responsibility for the content of the paper, including all claims, results, code, and references.

\bibliography{refs}
\bibliographystyle{icml2027}

\appendix
\onecolumn

\section{Experimental Details}
\label{app:details}

\textbf{Model.}
The 4-layer and 8-layer models have no dropout and no bias terms. They use rotary position encoding with base $10^6$ and RMSNorm with $\epsilon = 10^{-6}$.
Queries and keys pass through an RMSNorm over the dimensions of their head before the rotary encoding.
Linear and embedding weights start from $\mathcal{N}(0, 0.02^2)$, and RMSNorm gains start at one.
The feed-forward blocks are SwiGLU with hidden width 1{,}472 in the 4-layer model and 7{,}168 in the 8-layer model, and the input and output embeddings are tied.
The 12-layer model has feed-forward width 3072, a vocabulary of 50{,}304 tokens and untied input and output embeddings.

\begin{table}[h]
\caption{The three models. The 4-layer model is also trained on FineWeb-Edu, and the 12-layer model has the architecture of Pythia-160M.}
\label{tab:models}
\centering
\small
\begin{tabular}{@{}lccc@{}}
\toprule
 & 4-layer & 8-layer & 12-layer \\
\midrule
Parameters & 9.3M & \WideParamsMillions{}M & 162M \\
Heads per layer & 8 & 8 & 12 \\
Width & 320 & 1536 & 768 \\
Corpus & MiniMind & MiniMind & FineWeb-Edu \\
Training steps & 7{,}000 & 6{,}000 & 7{,}000 \\
Tokens read & 86M & 74M & 86M \\
Outcome & layer share & centroid & centroid \\
\bottomrule
\end{tabular}
\end{table}

\textbf{Corpora.}
The main corpus is the text-to-text pretraining file of
\href{https://modelscope.cn/datasets/gongjy/minimind_dataset}{MiniMind}
(CC BY-NC 4.0), which has 8.47M rows.
We train on 8{,}150{,}615 of them.
We exclude 4{,}004 rows whose text matches the validation or test text, 15{,}345 rows rejected by a quality filter set to require at least 20 characters and to drop rows flagged as containing personal information, and 298{,}863 rows that have no near-duplicate in the corpus, each matched in language and length to a row that has one.
We tokenize each row with the 6{,}400-token tokenizer of that project, append an end-of-sequence token, concatenate the rows in file order and cut the result into blocks of 385 tokens that do not overlap.
Training draws on a pool of 896{,}000 of these blocks, and the held-out ablation of Appendix~\ref{app:function} uses 512 further blocks outside every training pool.
The 4-layer and 12-layer experiments on
\href{https://huggingface.co/datasets/HuggingFaceFW/fineweb-edu}{FineWeb-Edu}
(\texttt{sample-10BT}, ODC-By) draw on overlapping source shards with different tokenizers.
For the 4-layer model we train a byte-level BPE tokenizer with 6{,}400 tokens on the first 10{,}000 rows of the first shard, with a minimum frequency of two, the full byte alphabet, and no prefix space, and we encode the corpus from row 10{,}000 on.
For the 12-layer model we use the Pythia tokenizer.
We encode the rows, append an end-of-sequence token to each document, concatenate the documents, and cut the result into blocks of 385 tokens that do not overlap.

\textbf{Batches and runs.}
A batch is 32 consecutive blocks. The first 384 tokens of a block are the input and the last 384 are the targets.
The base order of an initialization is a permutation of 28{,}000 batch indices, of which a 4-layer run reads the first 7{,}000.
A permutation moves whole batches and keeps the order of the blocks inside each batch.
The 8-layer runs permute the first 6{,}000 batches of their base order.
The 12-layer pool holds 112{,}000 batches, all 12-layer initializations share one base order, and an order permutes its first 7{,}000 batches.
The main, transfer and functional sets train on the main corpus, each with 32 initializations and 6 orders of every initialization, which gives 192 order runs per set.
The second-corpus set trains on FineWeb-Edu with 16 initializations and 8 orders of each, or 128 runs.
The screen covers 64 further initializations of the main corpus with eight orders each. The screened initializations are the 24 with the largest standard deviation of the layer share over the eight orders. The screened cohort is the \ScreenedModels{} runs of the \ScreenedInits{} of them that were trained on one machine; the other 10 were trained on a second machine and enter only the state exchanges (Appendix~\ref{app:interventions}).

\textbf{Optimizer and hardware.}
Table~\ref{tab:hyperparams} lists the optimizer and schedule settings.
Weight decay is decoupled and applies to every parameter except biases, normalization gains and embeddings, and global gradient norms are clipped to $1.0$.
With $T_0$ warmup steps and a schedule of $T$ steps, the learning rate rises linearly from $\eta/T_0$ at the first update to $\eta$ at step $T_0$.
It stays at $\eta$ until step $T_0 + 0.8\,(T-T_0)$ and then follows a cosine to $0.1\eta$ at step $T$.
All runs stop before this decay begins, except the 12-layer runs trained to step 28{,}000, where it begins at step 19{,}240.
Training uses bfloat16 autocast on the GPU, and the attention probe runs on a float32 copy of the model.
The main set, the second-corpus set, the screen and the screened cohort, the exchanges of weights with their Adam moments, and the 8-layer runs used RTX 5090 GPUs.
The transfer and functional sets, the eight-pair swap experiment of Appendix~\ref{app:ablation}, the weights-only exchanges and their noise control, the schedule variants, the layer-specific learning rates, the written heads and the 12-layer runs used RTX 4090 D GPUs.
The 12-layer prefix-swap experiment, with the unswapped runs of its pairs, ran once on an RTX 4090 D and once on an NVIDIA L4, which gives the device comparison.
The 64 runs of the held-out ablation (Appendix~\ref{app:function}) ran on an RTX 5070 Laptop GPU.
These runs used PyTorch 2.11.
The \UnselectedRuns{} runs trained again for the held-out ablation of the pairs of Figure~\ref{fig:design}b, and the same runs with batches of randomly drawn blocks, ran on an NVIDIA L4 with PyTorch 2.14.
Each comparison uses runs from one GPU model unless the device is the variable, with two exceptions stated in Appendices~\ref{app:written} and~\ref{app:moved}, and estimates from different sets, such as their order fractions, also differ in device.

\begin{table}[!htbp]
\caption{Optimizer and schedule settings. Every setting uses AdamW with $\beta_1=0.9$, $\beta_2=0.95$, $\epsilon=10^{-8}$, decoupled weight decay 0.01 and micro-batches of 32 blocks. Accum is the number of micro-batches per update, Stop the last training step and Schedule the length $T$ of the learning-rate schedule.}
\label{tab:hyperparams}
\centering
\small
\begin{tabular}{@{}lccccc@{}}
\toprule
Setting & Accum & Peak $\eta$ & Warmup & Stop & Schedule \\
\midrule
4-layer & 1 & $5\times 10^{-4}$ & 200 & 7{,}000 & 28{,}000 \\
4-layer, long warmup & 1 & $5\times 10^{-4}$ & 800 & 7{,}000 & 28{,}000 \\
4-layer, half $\eta$ & 1 & $2.5\times 10^{-4}$ & 200 & 7{,}000 & 28{,}000 \\
8-layer & 1 & $5\times 10^{-4}$ & 200 & 6{,}000 & 24{,}000 \\
12-layer & 1 & $6\times 10^{-4}$ & 200 & 7{,}000 & 24{,}000 \\
12-layer, 16$\times$ batch & 16 & $6\times 10^{-4}$ & 200 & 2{,}500 & 24{,}000 \\
12-layer, to step 28{,}000 & 1 & $6\times 10^{-4}$ & 200 & 28{,}000 & 24{,}000 \\
\bottomrule
\end{tabular}
\end{table}

\textbf{Probes.}
For the 4-layer and 8-layer models, the attention probe draws 64 sequences with seed 0. Each sequence is 50 token IDs drawn uniformly with replacement from $[36, 6400)$, followed by the same 50 tokens.
Positions are numbered from zero. For each query position $q$ from 50 to 98, the induction score takes the attention to position $q - 49$, and it averages over the 49 positions and the 64 sequences.
Summing over the heads of layer $l$ gives the layer score $L_l$, and the layer share is $L_3/(L_2+L_3)$.
The previous-token score is the mean attention from each token of the 64 probe sequences to the token just before it.
In the 4-layer runs the probe reads every 50 steps until step 4{,}000 and every 250 steps afterwards.
The final scores of a 4-layer run average the head scores over the readouts at steps 6{,}000, 6{,}250, 6{,}500, 6{,}750, and 7{,}000, and the final share is computed from these averages; the final scores of an 8-layer run average the five readouts from 5{,}000 to 6{,}000.
On FineWeb-Edu, layers 2 and 3 of the 4-layer model hold \LateMassEnglishPct\% of the summed score, against \LateMassMainPct\% on the main corpus.
The centroid is the mean layer index weighted by $L_l$, over layers 1 to 7 in the 8-layer model, where layer 0 holds less than 0.3\% of the summed score, and over all layers in the 12-layer model.
For the 12-layer model the probe draws 64 sequences with seed 0, each of 50 token IDs from $[2, 50277)$ followed by the same 50 tokens. Its readouts are 250 steps apart, and the final scores average the five readouts from step 6{,}000 to step 7{,}000.

\textbf{Forks, prefix swaps and state exchanges.}
In a \emph{fork} after \citet{frankle2020linear}, we copy the full training state of a run at step $t$ (the weights, the optimizer state, the learning-rate schedule and the random number generators) and permute the batches that remain. In the main set one run per initialization is forked at steps 50, 150, 250 and 500, with six forks per step.
$V(t)$ is the sample variance of the final share over the six forks of an initialization, averaged over initializations, $V(0)$ is the same variance over its six independent orders, and the fraction of order variance removed is $1 - V(t)/V(0)$.
In a \emph{prefix swap} between a donor run and a recipient run of one initialization, the swapped run starts from that initialization and reads the first 250 batches of the donor in the donor's order.
In the \emph{plain} swap it then reads at every later step the batch that the recipient reads there, so that it reads some batches twice and others never.
In the \emph{set-preserving} swap it reads every batch once: the recipient's batches that the swap displaced fill the later positions that the donor's batches left empty, in ascending step order and in their original relative order.
If the recipient reads batches $(1,2,3,4,5,6)$ and the donor's first two batches are $(5,3)$, the swapped run reads $(5,3,1,4,2,6)$.
With $y_{\mathrm{s}}$, $y_{\mathrm{r}}$ and $y_{\mathrm{d}}$ the outcomes of the swapped run, the recipient and the donor, the \emph{follow rate} is $(y_{\mathrm{s}}-y_{\mathrm{r}})/(y_{\mathrm{d}}-y_{\mathrm{r}})$ and the pooled slope is $\sum (y_{\mathrm{s}}-y_{\mathrm{r}})(y_{\mathrm{d}}-y_{\mathrm{r}}) / \sum (y_{\mathrm{d}}-y_{\mathrm{r}})^2$, summed over pairs and directions.
A \emph{state exchange} copies tensors of the donor's training state into the recipient at step 250 and leaves the recipient's batch order unchanged.
With both the weights and the Adam moments copied, the recipient continues as in a plain swap: it holds the donor's state after the donor's first 250 batches and then reads its own later batches.

\textbf{Pairs in the transfer set.}
Each of the 32 initializations has six runs with independent orders. The first run is the recipient and the other five are the donors, which gives the \TransferSetPairs{} pairs.
Each pair has a set-preserving swap run and a run that first shuffles the donor's first 250 batches uniformly at random and then applies the same swap, so that from step 250 on the two read the same batch at every step.
For Figure~\ref{fig:design}b, one donor of each initialization, fixed by the index of the initialization and not by any outcome, has its first 250 batches shuffled a second time with another seed, and the two shuffled runs of this donor form one of the 32 pairs.
For the slopes of Figure~\ref{fig:window}b we center the donor outcomes, the ordered-swap outcomes and the shuffled-swap outcomes of each initialization, each on its own mean over the five donors, and take the pooled least-squares slope of the centered swap outcome on the centered donor outcome.
Five further runs per initialization reshuffle the recipient's own first 250 batches; Table~\ref{tab:estimates} compares the variance of their final shares with that of the swapped runs.

\textbf{Batches of randomly drawn blocks.}
To test whether the effect in Figure~\ref{fig:design}b depends on batches that hold consecutive text, we permuted the 896{,}000 blocks of the training pool once and trained the \RandomBatchRuns{} runs of the 32 pairs again.
Every batch then holds 32 blocks drawn at random without replacement, while the initial weights, the index of the batch that each run reads at each step and everything else stay as before.
We compare these runs with the same \RandomBatchRuns{} runs trained with consecutive batches on the same GPU model (Appendix~\ref{app:function}).
Over the 32 pairs the final shares differ by \RandomBatchAllRms{} in root mean square with random batches and by \RandomBatchAllConsecutiveRms{} with consecutive batches, a ratio of \RandomBatchAllRatio{} \RandomBatchAllRatioCI{}, with intervals from resampling initializations.
Of the runs with random batches, \RandomBatchWeakRuns{} end with less induction attention in layers 2 and 3 than every run with consecutive batches (summed scores of \RandomBatchWeakLow{} to \RandomBatchWeakHigh{}, against a minimum of \RandomBatchFloor{}).
Without their pairs, which leaves \RandomBatchPairs{}, the two differences are \RandomBatchRms{} \RandomBatchRmsCI{} and \RandomBatchConsecutiveRms{} \RandomBatchConsecutiveRmsCI{} and the ratio is \RandomBatchRatio{} \RandomBatchRatioCI{}.
In these \RandomBatchPairs{} pairs the two shares differ by at least 0.1 in \RandomBatchLarge{} with random batches and in \RandomBatchConsecutiveLarge{} with consecutive batches, and different layers hold most of the induction attention in \RandomBatchFlip{} and \RandomBatchConsecutiveFlip{}.

\textbf{Functional measures.}
The measures use 512 sequences in which 50 random tokens repeat once.
The ablation means come from 512 control sequences of 100 distinct tokens.
The ablation acts before the output projection of the attention. It replaces every channel of every head of the ablated layer at every position with the mean of that channel at that position over the 512 control sequences.
For each repeated sequence we take the mean loss over target positions 51 to 99 and subtract the clean loss from the ablated loss. $\Delta_l$ is the mean of this difference over sequences.
For direct logit attribution we center the unembedding vector of the correct next token over the vocabulary. We multiply it by the gain of the final RMSNorm and by the inverse RMS that the clean forward pass has at that position.
$\mathrm{DL}_l$ is the dot product of this vector with what the eight heads of layer $l$ write to the residual stream after the output projection, averaged over query positions 50 to 98 and over sequences. MLP and embedding terms are not part of $\mathrm{DL}_l$.
The loss-increase share and the direct-logit share are $\Delta_3 / (\Delta_2 + \Delta_3)$ and $\mathrm{DL}_3 / (\mathrm{DL}_2 + \mathrm{DL}_3)$.
A run is excluded from a measure when either layer term is below $-2$ of its standard errors over the 512 sequences, or when the sum of the two terms is below 5\% of the clean loss or of the clean centered logit.
Table~\ref{tab:ablations} compares these ablations with the others of this paper.

\begin{table}[!htbp]
\caption{The ablations of this paper. They differ in their input, in what replaces the ablated output and in what is measured. The direct-logit share involves no ablation.}
\label{tab:ablations}
\centering
\small
\begin{tabular}{@{}>{\raggedright}p{3.3cm}>{\raggedright}p{3.2cm}>{\raggedright}p{5.2cm}>{\raggedright\arraybackslash}p{3.7cm}@{}}
\toprule
Ablation & Input & What replaces the output & Measured \tabularnewline
\midrule
Held-out ablation (Table~\ref{tab:heldout}, Appendix~\ref{app:function}) & 512 held-out blocks of the main corpus & Zero, for the whole attention of layer 3 or for some of its heads & Rise in the loss \tabularnewline
Loss-increase share (Sections~\ref{sec:setup} and~\ref{sec:mechanism}) & 512 sequences that repeat 50 random tokens once & For every head of layer 2 or of layer 3, its mean over 512 control sequences of distinct tokens & Rise in the loss on the repeated tokens; layer 3's share of the two rises \tabularnewline
Single head (Table~\ref{tab:ablation}, Figure~\ref{fig:pt}b) & The 64 probe sequences & For one head, its mean over all positions of the probe sequences & Fraction of layer 3's summed induction score removed \tabularnewline
Varying match position (Appendix~\ref{app:content-probe}) & 2{,}048 inputs that differ in their last token & For every head of a layer, or for its induction heads, its output on a control input whose last token does not occur in the prefix & Rise in the loss; layer 3's share of the two rises \tabularnewline
\bottomrule
\end{tabular}
\end{table}

\textbf{Statistics.}
A bootstrap resample draws initializations with replacement and keeps all runs, both directions and all conditions of a drawn initialization together. Intervals run from the 2.5th to the 97.5th percentile of 10{,}000 resamples.
Several comparisons have only 8 to 16 initializations, and their percentile intervals are approximate at that size.
For a correlation or a slope within initializations, we subtract the mean of each initialization from both variables and pool the centered products over initializations with at least three retained runs (two for the ablation correlations).
With $S_{xx}$, $S_{xy}$, and $S_{yy}$ the pooled sums, $r = S_{xy} / \sqrt{S_{xx} S_{yy}}$ and the slope is $S_{xy} / S_{xx}$.
For the order fraction of one set, let $s_{ik}$ be the final outcome of order $k$ of initialization $i$, with $n$ orders for every initialization.
The order variance $W$ is the mean over initializations of the unbiased variance of $s_{ik}$ across the $n$ orders.
The initialization variance $D$ is the unbiased variance of the initialization means minus $W/n$, the part of the order variance that remains in a mean of $n$ runs.
The order fraction is $W / (W + \max(D, 0))$, the fraction of the outcome variance that lies between the orders of one initialization in a one-way random-effects model.

\textbf{Writing an induction head.}
The written circuit has two parts. The first is a previous-token head in layer 1. Its query and key use the rotary position code and the mean direction of the layer input, so its attention score depends almost only on the offset between two positions and is largest at the preceding position. Its output writes the token at the preceding position into a subspace that the embeddings use least.
The second part is an induction head in layer 2 or 3. Its output adds the attended token to the residual stream.
We compute all matrices from the weights of the state at step 250 and from the activations of 256 random sequences that the probe does not use. We add each written matrix to the existing weights of the head, and we scale it to a fixed multiple of the Frobenius norm of those weights. The multiples are 2 for the query and key and 1.5 for the value and output of the previous-token head, and 6 and 1 for those of the induction head.
The \emph{random write} replaces the four written matrices of the induction head by Gaussian matrices of the same norms and writes the same previous-token head.
A third write adds Gaussian matrices of the same norms to the query and key of the induction head only, leaves its value and output unedited, and writes the same previous-token head.

For each of 10 initializations of the screened cohort we take the states at step 250 of two of its eight runs: the run whose final share is closest to 0.5, and the first of the remaining runs that has neither the highest nor the lowest final share.
We draw the target head of the written layer at random, and all writes into that layer share this head.
The previous-token head goes into the layer-1 head with the lowest sum of its induction score and its previous-token score, with ties to the smaller head index. Before this write, we run a canonical correlation analysis on the unedited state, between the layer-0 token representations and the attention inputs of layers 2 and 3, and keep its 20 leading coordinates as a code for token identity. After this write, we fit the decoders of the induction head on the edited state.
The query direction decodes these coordinates for the current token and the key direction decodes them for the preceding token, both by ridge regression with a penalty of $10^{-3}$ times the mean diagonal of the Gram matrix. They occupy the ten rotary pairs with the lowest frequencies.
The value direction targets 40 principal directions of the layer-0 attention inputs. We scale each embedding to unit RMS, apply the gain of the layer-0 attention norm, and center the result before we take the principal directions. We project the directions orthogonal to the mean input.
We divide the query and key directions by the gains of their normalizations and the output direction by the gain of the final RMSNorm. The value direction is not rescaled.

\section{Estimates and Intervals}
\label{app:estimates}

\begingroup\footnotesize\setlength{\tabcolsep}{3pt}
\begin{longtable}{@{}>{\raggedright\arraybackslash}p{.50\linewidth}>{\raggedright\arraybackslash}p{.17\linewidth}>{\raggedright\arraybackslash}p{.29\linewidth}@{}}
\caption{The estimates of this paper and the runs behind them, with 95\% intervals in brackets, from bootstraps over initializations unless marked. Correlations and slopes are within initializations. Entries without an interval are counts, medians over runs or single fractions, or rest on at most four initializations or runs.}
\label{tab:estimates}\\
\toprule
Quantity & Runs & Estimate \\
\midrule
\endfirsthead
\toprule
Quantity & Runs & Estimate \\
\midrule
\endhead
\bottomrule\endfoot
\multicolumn{3}{@{}l}{\emph{Section~\ref{sec:order}}} \\
RMS difference in final share, two orders of the same first 250 batches & 32 pairs, transfer set & \FixedPrefixRms{} \FixedPrefixShuffleRmsCI{} \\
The same for two independent orders of one initialization & \MajorityFlipIndependentPairs{} pairs, transfer set & \FixedPrefixIndependentRms{} \FixedPrefixIndependentRmsCI{} \\
Ratio of the two RMS differences & & \PrefixRatioValue{} \PrefixRatioCI{} \\
Pairs whose larger-share layer differs & the same pairs & \MajorityFlipShuffleCount{} of \MajorityFlipShufflePairs{}; \MajorityFlipIndependentCount{} of \MajorityFlipIndependentPairs{} \\
RMS difference in final share, two orders of the same first 250 batches: batches of randomly drawn blocks; consecutive batches & \RandomBatchPairs{} of the 32 pairs, trained again & \RandomBatchRms{} \RandomBatchRmsCI{}; \RandomBatchConsecutiveRms{} \RandomBatchConsecutiveRmsCI{} \\
Ratio of these two RMS differences & & \RandomBatchRatio{} \RandomBatchRatioCI{} \\
The same ratio over all 32 pairs & the 32 pairs, trained again & \RandomBatchAllRatio{} \RandomBatchAllRatioCI{} \\
RMS change of the final share on another GPU model, order unchanged; mean absolute change & highest-share and lowest-share run of each initialization of the screened cohort (28 runs) & \SecondGpuRms{}; \SecondGpuDiff{} \SecondGpuDiffCI{} \\
Order variance removed by sharing 250 steps; \MainSetForkOneFifty{} steps & main set & \MainSetFrac{} \MainSetFracci{}; \MainSetFracOneFifty{} \\
Summed induction score of layers 2 and 3 at step 250 over its final value, median & \TopHeadEarlyRuns{} runs, main set & \EarlyTwoFifty{} \\
Score of the strongest induction head at step 250; at initialization; at step 7{,}000 (medians) & \TopHeadEarlyRuns{} runs, main set & \TopHeadEarlyTwoFiftyMedian{}; \TopHeadEarlyInitMedian{}; \TopHeadEarlyLastMedian{} \\
Slope of the recipient's final share on the donor's, donor's order; shuffled & \TransferSetPairs{} pairs, transfer set & \FixedPrefixSlopeR{} \FixedPrefixSlopeRci{}; \FixedPrefixSlopeS{} \FixedPrefixSlopeSci{} \\
The same swap as the pooled slope of Appendix~\ref{app:details}, on the gap between donor and recipient & \TransferSetPairs{} pairs, transfer set & \TransferSetP{} \TransferSetPci{} \\
Variance of the final share after reshuffling a run's own first 250 batches, over that after replacing them with a donor's & five runs of each kind per initialization, transfer set & \TransferSetTau{} \TransferSetTauci{} \\
Order fraction of the final outcome: main; transfer; functional set & 192 runs each & \MainOrderFraction{} \MainOrderFractionCI{}; \TransferOrderFraction{} \TransferOrderFractionCI{}; \FunctionalOrderFraction{} \FunctionalOrderFractionCI{} \\
Order fraction: second-corpus set; 12 layers & 128; \TwelveRuns{} runs & \EnglishOrderFraction{} \EnglishOrderFractionCI{}; \TwelveOrderFraction{} \TwelveOrderFractionCI{} \\
\midrule
\multicolumn{3}{@{}l}{\emph{Section~\ref{sec:mechanism}}} \\
Correlation of the final share with the strongest previous-token score of layer 2; of layer 1 & functional set & \FunctionalPrevTwo{} \FunctionalPrevTwoCI{}; \FunctionalPrevOne{} \FunctionalPrevOneCI{} \\
The same two correlations & second-corpus set & \EnglishPrevTwo{} \EnglishPrevTwoCI{}; \EnglishPrevOne{} \EnglishPrevOneCI{} \\
Median fraction of the layer-3 score removed by each ablation, by share group & screened cohort; functional set & Table~\ref{tab:ablation-grid} \\
Correlation of the share with $z$, $\rho$ for the layer-2 head minus $\rho$ for the layer-1 head & \ScreenedMovementModels{} models, screened cohort; \UnscreenedMovementModels{} models, functional set & \ScreenedMovement{} \ScreenedMovementCI{}; \UnscreenedMovement{} \UnscreenedMovementCI{} \\
Contrast of $z$ between the donor's order and a shuffle of the same first 250 batches; of the layer share & \HeldoutRuns{} retrained runs of \HeldoutInits{} initializations, transfer set & \ReorderUpstreamContrast{} \ReorderUpstreamContrastCI{}; \ReorderShareContrast{} \ReorderShareContrastCI{} \\
Pooled slope of $z$ under the set-preserving swap; of the layer share & 8 pairs, main set & \SwapUpstreamKeepPooled{} \SwapUpstreamKeepPooledCI{}; \SwapUpstreamLayerKeepPooled{} \SwapUpstreamLayerKeepPooledCI{} \\
Correlation of the final share with the summed previous-token score of layer 2 at step 350; with the share at step 350; their difference & functional set & \FunctionalEarlyPrev{} \FunctionalEarlyPrevCI{}; \FunctionalEarlyShare{} \FunctionalEarlyShareCI{}; \FunctionalEarlyLead{} \FunctionalEarlyLeadCI{} \\
The same difference & second-corpus set & \EnglishEarlyLead{} \EnglishEarlyLeadCI{} \\
The two correlations at step 350 with the strongest head in place of the sum over heads & functional set & \EarlyThreeFiftyPrevMax{} \EarlyThreeFiftyPrevMaxCI{}; \EarlyThreeFiftyTopShare{} \EarlyThreeFiftyTopShareCI{} \\
Follow rate, weights with Adam moments; moments alone & \StatePartsPairs{} pairs, \StatePartsDirections{} directions & \StatePartsFull{} \StatePartsFullCI{}; \StatePartsAdam{} \StatePartsAdamCI{} \\
Slope of the change in final share on the gap between two runs, after replacing the weights at step 250; after Gaussian noise of the same norm & \WeightControlInits{} initializations, transfer set & \WeightSwapLate{} \WeightSwapLateCI{}; \WeightNoiseLate{} \WeightNoiseLateCI{} \\
RMS distance from the second run's final share, as a fraction of that distance before the edit: after the replacement; after the noise & the same runs & \WeightSwapLateDistance{} \WeightSwapLateDistanceCI{}; \WeightNoiseLateDistance{} \WeightNoiseLateDistanceCI{} \\
RMS change of the final share after the replacement; after the noise; difference & the same runs & \ExchangeTwoFiftyExchangeRms{}; \ExchangeTwoFiftyNoiseRms{}; \ExchangeTwoFiftyRmsGap{} \ExchangeTwoFiftyRmsGapCI{} \\
The two slopes at step 100; the two distance fractions & the same initializations & \WeightSwapEarly{} \WeightSwapEarlyCI{}; \WeightNoiseEarly{} \WeightNoiseEarlyCI{}; \WeightSwapEarlyDistance{} \WeightSwapEarlyDistanceCI{}; \WeightNoiseEarlyDistance{} \WeightNoiseEarlyDistanceCI{} \\
Follow rate, weights alone & \WeightsOnlySecondPairs{} pairs of screened initializations, \WeightsOnlySecondDirections{} directions & \WeightsOnlyFullF{} \\
Final share after a write into layer 3 minus layer 2, constructed head; random write & \WrittenWriteStates{} states of \WrittenWriteInits{} initializations & \WrittenDdir{} \WrittenDdirci{}; \WrittenDrand{} \WrittenDrandci{} \\
The same difference in the share over the 14 heads that neither write touched, constructed head & the same states & \WriteRestShare{} \WriteRestShareCI{} \\
Correlation of the layer share with the loss-increase share; with the direct-logit share & functional set & \FunctionalSetAblR{} \FunctionalSetAblRci{}; \FunctionalSetDlaR{} \FunctionalSetDlaRci{} \\
Correlation of the layer share with layer 3's share of content-dependent attention & functional set & \VaryingMatchAqR{} \VaryingMatchAqRci{} \\
Held-out loss increase from zeroing layer-3 attention, after the high-share minus the low-share donor: prefix in the donor's order; shuffled & \HeldoutRuns{} runs of \HeldoutInits{} initializations, transfer set & \HeldoutOrderedGap{} \HeldoutOrderedGapCI{}; \HeldoutShuffledGap{} \HeldoutShuffledGapCI{} nats \\
Difference between these two contrasts; on targets that occurred earlier in the context & the same runs & \HeldoutAblCost{} \HeldoutAblCostci{}; \HeldoutAblSeen{} \HeldoutAblSeenci{} nats \\
The same difference with only the induction heads of layer 3 set to zero; with only its other heads & the same runs & \HeldoutHeadsInduction{} \HeldoutHeadsInductionCI{}; \HeldoutHeadsRest{} \HeldoutHeadsRestCI{} nats \\
Slope of the difference in that loss increase on the difference in layer share, within pairs of runs that differ only in the order of the first 250 batches & \ReorderFunctionPairs{} pairs among the same runs & \HeldoutPairSlope{} \HeldoutPairSlopeCI{} nats per unit of share \\
Held-out loss difference between a run with the prefix in the donor's order and its shuffled counterpart, no ablation (mean absolute value) & the same runs & \HeldoutCleanDiff{} nats \\
Slope of the difference in loss-increase share on the difference in layer share, between runs that differ only in the order of their first 250 batches; the same for the direct-logit share & \ReorderFunctionPairs{} pairs among the same runs & \ReorderLossSlope{} \ReorderLossSlopeCI{}; \ReorderLogitSlope{} \ReorderLogitSlopeCI{} \\
\midrule
\multicolumn{3}{@{}l}{\emph{Section~\ref{sec:scope}}} \\
Follow rate after copying the first 250 batches (plain swap), FineWeb-Edu; 8 layers & 8 pairs each & \SecondCorpusEarly{} \SecondCorpusEarlyci{}; \EightSwapEarly{} \EightSwapEarlyci{} \\
Order SD of the centroid, 8 layers; 12 layers & 10 initializations; \TwelveInits{} initializations & \EightSwapSD{} \EightSwapSDci{}; \TwelveOrderSD{} \TwelveOrderSDci{} ($\chi^2$ interval) \\
Order variance left (one minus the fraction removed in Table~\ref{tab:scope}) after sharing 250; 1{,}000; 2{,}000 steps, 12 layers & \TwelveParents{} initializations & \TwelveRtwofifty{} \TwelveRtwofiftyci{}; \TwelveRthousand{} \TwelveRthousandci{}; \TwelveRtwothousand{} \TwelveRtwothousandci{} \\
RMS change between GPU models over the RMS gap between two orders, 12 layers; 4 layers & 16 runs; 28 runs & \TwelveSwapCardRatio{}; \SecondGpuCardRatio{} \\
Order SD with 16$\times$ batches over the standard order SD & \TwelveRuns{} runs each & \TwelveBatchRatio{} \TwelveBatchBoot{} \\
Order SD at step 28{,}000 over that at step 7{,}000 & \TwelveLongRuns{} runs & \TwelveLongRho{} \TwelveLongRhoBootci{} \\
SD of the centroid across data seeds, public Pythia-160M runs & \PublicDataOrderRuns{} runs & \PublicDataOrderSD{} layers \\
\end{longtable}
\endgroup

\section{Details of Individual Results}

\subsection{Ablation of previous-token heads}
\label{app:ablation}

\begin{figure}[!htbp]
\centering
\includegraphics[width=0.5\textwidth]{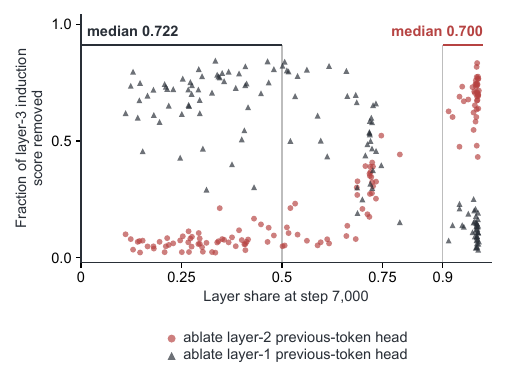}
\caption{The ablations of Figure~\ref{fig:pt}b in the \GridFunctionalStrong{} models of the functional set with a layer-3 induction score of at least 0.3. Each model contributes two points. The correlation in the text uses the \UnscreenedMovementModels{} of them that come from initializations with at least two such models.}
\label{fig:movement-first-set}
\end{figure}

In each model we choose four heads by the previous-token scores from the readout at step 7{,}000.
$P_2$ and $P_1$ are the heads with the highest previous-token score in layers 2 and 1, and $C_2$ and $C_1$, the controls, are the heads with the lowest score in the same layers.
To ablate a head, we replace its output with the mean of that output over all positions of all 64 probe sequences, at the input of the attention output projection, so that the head's write into the residual stream becomes the mean of that write.
We ablate one head at a time and rerun the probe.
With $L_l$ the layer score at step 7{,}000 and $L_l^{X}$ the same sum after ablating head $X$, the fraction removed is $\rho(X \to l) = 1 - L_l^{X} / L_l$.
The share in this analysis is $s=L_3/(L_2+L_3)$ from the same probe pass, and $z=\rho(P_2\to 3)-\rho(P_1\to 3)$.
The correlation of $s$ with $z$ keeps models with $L_3\ge 0.3$ and initializations with at least two such models.
Figure~\ref{fig:movement-first-set} shows the ablations in the functional set, which was not screened.

\paragraph{All four ablations.}
Table~\ref{tab:ablation-grid} gives $\rho(X \to 3)$ for each of the four ablations in the two share groups, where the low-share group keeps models with $L_3 \ge 0.3$.
The remaining \GridScreenedOther{} models of the screened cohort and \GridFunctionalOther{} of the functional set fall in neither group: their share lies between 0.5 and 0.9, or it is at most 0.5 with $L_3 < 0.3$.
The control head of layer 2 is not neutral in the low-share group.
In all \GridScreenedLowControlInduction{} of its models in the screened cohort and all \GridFunctionalLowControlInduction{} in the functional set, $C_2$ is itself an induction head with a score of at least 0.3, so its $\rho$ shows that the induction heads of layer 3 also depend on an induction head of layer 2.
The induction score of layer 2 in turn depends on $P_1$: in the \UpstreamTwoModels{} screened-cohort models with $s \le 0.5$ and $L_2 \ge 0.3$, ablating $P_1$ removes a median \UpstreamTwoPreviousMedian{} \UpstreamTwoPreviousCI{} of the layer-2 induction score, against \UpstreamTwoControlMedian{} \UpstreamTwoControlCI{} for $C_1$.

\begin{table}[!htbp]
\caption{Median fraction of the layer-3 induction score lost when one head is ablated, with 95\% intervals. The share groups are $s \ge 0.9$ and $s \le 0.5$, with their numbers of models and initializations in parentheses.}
\label{tab:ablation-grid}
\centering
\footnotesize
\setlength{\tabcolsep}{3.5pt}
\begin{tabular}{@{}llcccc@{}}
\toprule
Set & Share group & $P_2$ & $C_2$ & $P_1$ & $C_1$ \\
\midrule
Screened & high (\GridScreenedHighModels{}, \GridScreenedHighInits{}) & \GridScreenedHighPtwo{} \GridScreenedHighPtwoCI{} & \GridScreenedHighCtwo{} \GridScreenedHighCtwoCI{} & \GridScreenedHighPone{} \GridScreenedHighPoneCI{} & \GridScreenedHighCone{} \GridScreenedHighConeCI{} \\
Screened & low (\GridScreenedLowModels{}, \GridScreenedLowInits{}) & \GridScreenedLowPtwo{} \GridScreenedLowPtwoCI{} & \GridScreenedLowCtwo{} \GridScreenedLowCtwoCI{} & \GridScreenedLowPone{} \GridScreenedLowPoneCI{} & \GridScreenedLowCone{} \GridScreenedLowConeCI{} \\
Functional & high (\GridFunctionalHighModels{}, \GridFunctionalHighInits{}) & \GridFunctionalHighPtwo{} \GridFunctionalHighPtwoCI{} & \GridFunctionalHighCtwo{} \GridFunctionalHighCtwoCI{} & \GridFunctionalHighPone{} \GridFunctionalHighPoneCI{} & \GridFunctionalHighCone{} \GridFunctionalHighConeCI{} \\
Functional & low (\GridFunctionalLowModels{}, \GridFunctionalLowInits{}) & \GridFunctionalLowPtwo{} \GridFunctionalLowPtwoCI{} & \GridFunctionalLowCtwo{} \GridFunctionalLowCtwoCI{} & \GridFunctionalLowPone{} \GridFunctionalLowPoneCI{} & \GridFunctionalLowCone{} \GridFunctionalLowConeCI{} \\
\bottomrule
\end{tabular}
\end{table}

\paragraph{Swapping the early order.}
Among the first 16 initializations of the main set by index, we kept the eight with the largest gap between their highest and lowest final share.
For each we reran the two runs with these shares on the GPU model of the swaps and trained, under the set-preserving and under the plain swap, each run with the first 250 batches of the other.
All \SwapUpstreamWeights{} final models come from one GPU model, and shifts and gaps are measured among them.
The summed induction score of layer 3, the denominator of $z$, exceeds 0.2 in every one of these models and is below 0.3 in \SwapUpstreamLayerThreeBelow{} of them; all of them enter the slopes below.
Under the set-preserving swap, the pooled slope over the 16 directions is \SwapUpstreamLayerKeepPooled{} \SwapUpstreamLayerKeepPooledCI{} for the layer share, \SwapUpstreamKeepPooled{} \SwapUpstreamKeepPooledCI{} for $z$, \SwapFunctionLossKeepPooled{} \SwapFunctionLossKeepPooledCI{} for the loss-increase share and \SwapFunctionLogitKeepPooled{} \SwapFunctionLogitKeepPooledCI{} for the direct-logit share.
The mean follow rate of $z$ is lower, \SwapUpstreamKeepAllMean{} \SwapUpstreamKeepAllCI{} over all 16 directions and \SwapUpstreamKeepMean{} \SwapUpstreamKeepCI{} over the \SwapUpstreamKeepDirections{} directions of the \SwapUpstreamKeepPairs{} pairs whose two retrained runs differ in $z$ by at least 0.2.
In the other two pairs the two retrained runs differ in $z$ by less than 0.2, so their follow rates are ratios of small numbers.
In \SwapUpstreamKeepOppositePairs{} of the eight pairs the run with the higher layer share has the lower $z$. One of them is among the six pairs whose runs differ in $z$ by at least 0.2.
Under the plain swap the mean follow rate of $z$ over the same \SwapUpstreamPlainDirections{} directions is \SwapUpstreamPlainMean{} \SwapUpstreamPlainCI{}.

\paragraph{Reordering a fixed prefix.}
The \HeldoutRuns{} models of the held-out ablation (Appendix~\ref{app:function}) differ within an initialization in the donor whose first 250 batches they read, the highest-share or the lowest-share one, and in whether these batches keep the donor's order ($R$) or are shuffled ($S$).
Over the \HeldoutInits{} initializations, $(z_{R,\mathrm{high}} - z_{S,\mathrm{high}}) - (z_{R,\mathrm{low}} - z_{S,\mathrm{low}})$ averages \ReorderUpstreamContrast{} \ReorderUpstreamContrastCI{}, against \ReorderShareContrast{} \ReorderShareContrastCI{} for the same contrast of the layer share.
Only \ReorderStrongInits{} initializations have $L_3 \ge 0.3$ in all four models, and elsewhere $z$ is a ratio of small numbers, so this comparison does not show whether the order within a fixed prefix moves the dependence.
Across the \ReorderStrongModels{} of these models with $L_3 \ge 0.3$, $z$ correlates with the share within initializations at $r=\ReorderShareDependence$ \ReorderShareDependenceCI{}.

\subsection{Scores of single heads}
\label{app:head-role}

In the \TopHeadEarlyRuns{} runs of the main set, the head with the highest induction score at step 250 lies in layer 0 in \TopHeadEarlyZeroLayer{} runs, in layer 2 in \TopHeadEarlyTwoLayer{} and in layer 3 in \TopHeadEarlyThreeLayer{}.
Its score has a median of \TopHeadEarlyTwoFiftyMedian{} and a maximum of \TopHeadEarlyTwoFiftyMax{}, against a median of \TopHeadEarlyInitMedian{} at initialization and of \TopHeadEarlyLastMedian{} for the strongest head at step 7{,}000.

The early comparison of Figure~\ref{fig:pt}c does not depend on summing over heads.
In the functional set, layer 3's share of the two strongest induction heads, one per layer, correlates with the final share at $r=\EarlyTwoFiftyTopShare$ \EarlyTwoFiftyTopShareCI{} at step 250 and $\EarlyThreeFiftyTopShare$ \EarlyThreeFiftyTopShareCI{} at step 350, against $\EarlyTwoFiftyShare$ \EarlyTwoFiftyShareCI{} and $\EarlyThreeFiftyShare$ \EarlyThreeFiftyShareCI{} for the layer share.
The strongest previous-token score of layer 2 gives $\EarlyTwoFiftyPrevMax$ \EarlyTwoFiftyPrevMaxCI{} and $\EarlyThreeFiftyPrevMax$ \EarlyThreeFiftyPrevMaxCI{}, against $\EarlyTwoFiftyPrevSum$ \EarlyTwoFiftyPrevSumCI{} and $\EarlyThreeFiftyPrevSum$ \EarlyThreeFiftyPrevSumCI{} for the sum over its heads.

The layer share sums the scores of a layer's heads, so it could change while the same heads remain induction heads.
In the 32 pairs of Figure~\ref{fig:design} this is the exception.
With the final scores of Appendix~\ref{app:details} and the formation threshold of 0.3, the same heads of layers 2 and 3 are induction heads in both runs in \HeadPairsSame{} pairs.
In the other \HeadPairsCountsDiffer{}, layer 2 or layer 3 has a different number of induction heads in the two runs, and in \HeadPairsLayerSet{} of these one of the two layers has an induction head in only one run.
With a threshold of 0.2 the number of induction heads differs in \HeadPairsCountsDifferLow{} pairs, and with 0.4 in \HeadPairsCountsDifferHigh{}.
Among the \MajorityFlipIndependentPairs{} pairs with independent orders it differs in \HeadPairsIndependentCountsDiffer{}, and one of the two layers has an induction head in only one run in \HeadPairsIndependentLayerSet{}.

\subsection{State exchanges}
\label{app:interventions}

\paragraph{Weights against noise of the same norm.}
In each of the \WeightControlInits{} initializations of the transfer set, we take two runs with independent orders and replace every parameter of the first at step 250 by that of the second, keeping the optimizer state and the later batch order of the first.
The control adds Gaussian noise to every parameter tensor of the first run, scaled to the Frobenius norm of the difference between the two runs in that tensor.
With $g$ the gap between the final shares of the two unedited runs, the slope through the origin of the change in the first run's final share on $g$ is \WeightSwapLate{} \WeightSwapLateCI{} for the replacement and \WeightNoiseLate{} \WeightNoiseLateCI{} for the noise.
In root mean square, the final share of the edited run lies \WeightSwapLateRmsToDonor{} from that of the second run, against \WeightDonorGapRms{} for the unedited run, a ratio of \WeightSwapLateDistance{} \WeightSwapLateDistanceCI{}, and it ends closer to the second run in \WeightSwapLateCloser{} of the \WeightControlInits{} initializations.
After the noise the ratio is \WeightNoiseLateDistance{} \WeightNoiseLateDistanceCI{} and the run ends closer in \WeightNoiseLateCloser{}.
The final share itself moves by \ExchangeTwoFiftyExchangeRms{} in root mean square after the replacement and by \ExchangeTwoFiftyNoiseRms{} after the noise, a difference of \ExchangeTwoFiftyRmsGap{} \ExchangeTwoFiftyRmsGapCI{}.
At step 100 the two slopes are \WeightSwapEarly{} \WeightSwapEarlyCI{} and \WeightNoiseEarly{} \WeightNoiseEarlyCI{}, and the two distance ratios \WeightSwapEarlyDistance{} \WeightSwapEarlyDistanceCI{} and \WeightNoiseEarlyDistance{} \WeightNoiseEarlyDistanceCI{}, so the weights at step 100 carry less of the difference between the two runs.

\paragraph{Parts of the training state.}
The state exchanges of Figure~\ref{fig:interventions}a use \StatePartsPairs{} of the 24 screened initializations: the four with the largest gap between their highest and lowest final share among the \ScreenedInits{} of the screened cohort, and the four with the largest gap among the other 10 screened initializations. The two runs with these shares form a pair.
At step 250, we copy a set of parameter tensors from the donor into the recipient, together with the Adam moments of these tensors, and the recipient continues on its own batch order.
Among the components exchanged with their moments (the embedding, the attention of each layer, and the four feed-forward blocks together), the attention of layer 2 gives the highest follow rate, \StatePartsAttn{} \StatePartsAttnci{}, and the next is \StatePartsOtherMax{}, for the feed-forward blocks.
The weights-only exchange, in which the recipient keeps its own Adam moments, uses \WeightsOnlySecondPairs{} further pairs of screened initializations with final shares at most 0.35 and at least 0.65, and gives a mean follow rate of \WeightsOnlyFullF{} over its \WeightsOnlySecondDirections{} directions, measured against the two unedited states continued on the same GPU model.
No subset of components that we tried carried nearly all of the difference in every pair.
A set of five components (the attention of layers 1 and 2 and the feed-forward blocks of layers 0 to 2) was selected in weights-only exchanges in two further pairs of runs, from two of the initializations of Figure~\ref{fig:interventions}a, where it reached a mean follow rate of \WeightsOnlyFirstFiveF{}.
In the \WeightsOnlySecondPairs{} pairs above the same set gave \WeightsOnlyFiveF{}, and the attention of layers 1 and 2 with the feed-forward block of layer 1 gave \WeightsOnlyThreeF{}.

\subsection{Written heads}
\label{app:written}

The \WrittenWriteStates{} states at step 250 come from the \WrittenWriteInits{} initializations of the screened cohort that are not among the \StatePartsPairs{} of the state exchanges with Adam moments (Appendix~\ref{app:interventions}). Four of them also supply the pairs of the weights-only exchange.
Each state continues with the constructed head written into layer 2 or into layer 3, with the random write into each of the two layers, and with the write of a random query and key alone into each of the two layers.
The final share after the write into layer 3 minus that after the write into layer 2 averages \WrittenDdir{} \WrittenDdirci{} for the constructed head, \WrittenDrand{} \WrittenDrandci{} for the random write and \WrittenDrandqk{} \WrittenDrandqkci{} for the random query and key alone.
A random write thus lowers the share of its layer, as does a random query and key with the value and output left unedited.
In the unedited runs of these states, which were trained on an RTX 5090 while the written runs continue on an RTX 4090 D, layer 3 holds the larger final share in \WrittenOrigThreeDominant{} of the \WrittenWriteStates{} states. It does so in \WrittenThreeDominant{} states after the write into layer 3, and layer 2 does so in \WrittenTwoDominant{} after the write into layer 2.

The scores of the written induction heads fall before they rise. Directly after the write their median is \WriteInstantDirectedAfterMedian{}. At step 300, the first probe reading of the continued runs, the \WriteEarlyDirectedRuns{} heads score a median \WriteEarlyDirectedThreeHundredMedian{} and at most \WriteEarlyDirectedThreeHundredMax{}, and at step 500 at most \WriteEarlyDirectedFiveHundredMax{}. All of them score at least 0.3 at step 1{,}000, and they average \WrittenHeadEnd{} at step 7{,}000.
The shift of the share lies in the written head.
Computed over the 14 heads of layers 2 and 3 that neither write touched, the share after the write into layer 3 minus that after the write into layer 2 averages \WriteRestShare{} \WriteRestShareCI{} and is positive in \WriteRestSharePositive{} of the \WrittenWriteStates{} states.
The seven other heads of layer 3 sum to \WriteRestLayerThree{} \WriteRestLayerThreeCI{} more after the write into layer 3 than after the write into layer 2.
The seven other heads of layer 2 sum to \WriteRestLayerTwo{} \WriteRestLayerTwoCI{} less after the write into layer 2 than after the write into layer 3, so a head written into layer 2 displaces the other induction heads of that layer.
The scores directly after the write, before any update, come from applying the same write to the stored states at step 250.
There the written heads score a median \WriteInstantDirectedAfterMedian{} and at most \WriteInstantDirectedAfterMax{}, up from \WriteInstantDirectedBeforeMedian{} before the write, the heads of the random writes score at most \WriteInstantRandomAfterMax{}, and the previous-token score of the written layer-1 head rises from a median \WriteInstantDirectedBeforePrevious{} to \WriteInstantDirectedAfterPrevious{}.

\subsection{Functional shares}
\label{app:function}

We measured the loss-increase share and the direct-logit share of Appendix~\ref{app:details} on the \FunctionalSetRuns{} final models of the functional set.
The exclusion rule removes \FunctionalSetExcluded{} runs from the loss-increase share, and with them included the correlation is the same to three decimals, \FunctionalSetSensShareR{}.
Whether the loss on repeated sequences itself varies with the layer share is not settled by our runs: in the main set its slope on the share within initializations is \MainSetLossSlope{} \MainSetLossSlopeCI{} nats per unit of share, an interval that includes zero and a sizeable effect.

On held-out text of the main corpus, the cost of removing a layer follows the early order.
For \HeldoutInits{} of the 32 initializations of the transfer set, taken by index and not by outcome, we trained four prefix-swap runs on an RTX 5070 Laptop GPU: the runs that read the first 250 batches of the initialization's highest-share and of its lowest-share donor, in the donor's order ($R$) and shuffled ($S$).
Let $A$ be the increase in the loss on the 512 held-out blocks of the main corpus when the output of layer 3's attention is set to zero at every position.
Per initialization, $A_{R,\mathrm{high}} - A_{R,\mathrm{low}}$ averages \HeldoutOrderedGap{} \HeldoutOrderedGapCI{} nats and is positive in \HeldoutOrderedGapPos{} of \HeldoutInits{} initializations, and $A_{S,\mathrm{high}} - A_{S,\mathrm{low}}$ averages \HeldoutShuffledGap{} \HeldoutShuffledGapCI{}.
The difference between the two averages \HeldoutAblCost{} \HeldoutAblCostci{} (positive in \HeldoutAblPos{} initializations).
It is \HeldoutAblSeen{} \HeldoutAblSeenci{} nats on targets that occurred earlier in the context, \HeldoutSeenPct\% of the held-out targets, and \HeldoutAblUnseenLthree{} \HeldoutAblUnseenLthreeci{} on targets that did not. On these other targets, the same difference for setting the attention of layer 2 to zero is \HeldoutAblUnseenLtwo{} \HeldoutAblUnseenLtwoci{}.
A difference in the same direction remains when only the induction heads of layer 3 are set to zero.
In each final model we set to zero, at the input of the attention output projection, only the heads of layer 3 whose final induction score is at least 0.3, or only its other heads.
\HeldoutHeadsModels{} of the \HeldoutRuns{} models have such a head, and the first ablation leaves the others unchanged, so its difference reflects both whether layer 3 has an induction head and how much such heads contribute.
The difference is then \HeldoutHeadsInduction{} \HeldoutHeadsInductionCI{} nats for the induction heads (positive in \HeldoutHeadsInductionPos{} initializations) and \HeldoutHeadsRest{} \HeldoutHeadsRestCI{} for the other heads; on targets that occurred earlier in the context it is \HeldoutHeadsInductionSeen{} \HeldoutHeadsInductionSeenCI{} and \HeldoutHeadsRestSeen{} \HeldoutHeadsRestSeenCI{}.
The two values need not sum to the difference for the whole layer, since the heads of a layer do not act additively.
With no ablation, the held-out loss of the \HeldoutRuns{} models averages \HeldoutBaseLoss{} nats, and the losses of an $R$ run and of its $S$ run differ by \HeldoutCleanDiff{} nats in absolute value on average. Setting the attention of layer 3 to zero raises the loss by \HeldoutMeanRise{} nats on average.

An $R$ run and the $S$ run of the same donor differ only in the order of their first 250 batches, which gives \ReorderFunctionPairs{} pairs among these \HeldoutRuns{} models, distinct from the 32 pairs of Section~\ref{sec:order}.
The donors were chosen for their shares and not for $A$, which widens the range of share differences among these pairs.
The run of a pair with the larger final layer share has the larger $A$ in \HeldoutPairSame{} pairs, and in \HeldoutPairLargeSame{} of the \HeldoutPairLarge{} whose final shares differ by at least 0.1.
The difference in $A$ has a slope through the origin of \HeldoutPairSlope{} \HeldoutPairSlopeCI{} nats per unit of the difference in share, with an uncentred correlation of \HeldoutPairR{} \HeldoutPairRCI{}.
On targets that occurred earlier in the context the slope is \HeldoutPairSeenSlope{} \HeldoutPairSeenSlopeCI{} and the two differences have the same sign in \HeldoutPairSeenSame{} pairs.

For the \UnselectedPairs{} pairs of Figure~\ref{fig:design}b, whose donors were not chosen by outcome, we trained the \UnselectedRuns{} runs again on another GPU model to obtain their final weights.
Their final shares differ from those of the original runs by \UnselectedShareRms{} in root mean square.
The run of a pair with the larger final layer share has the larger $A$ in \UnselectedSame{} pairs; in \UnselectedSmall{} of the \UnselectedPairs{} the two shares differ by less than 0.02.
The slope through the origin is \UnselectedSlope{} \UnselectedSlopeCI{} nats per unit of the difference in share, smaller than among the chosen donors, with an uncentred correlation of \UnselectedR{} \UnselectedRCI{}.
On targets that occurred earlier in the context the slope is \UnselectedSeenSlope{} \UnselectedSeenSlopeCI{} and the two differences have the same sign in \UnselectedSeenSame{} pairs.
With no ablation, the held-out losses of the two runs of a pair differ by \UnselectedCleanDiff{} nats in absolute value on average.

The two functional shares also follow the early order in the \ReorderFunctionPairs{} pairs of Table~\ref{tab:pairs}.
For each pair we compare the difference in a functional share between the two runs with the difference in their layer share, both from the final weights.
The slope through the origin is \ReorderLossSlope{} \ReorderLossSlopeCI{} for the loss-increase share and \ReorderLogitSlope{} \ReorderLogitSlopeCI{} for the direct-logit share.
In all \ReorderLossLargePairs{} pairs whose layer shares at step 7{,}000 differ by at least 0.1 (\HeldoutPairLarge{} pairs by the final share used above), both functional shares differ in the same direction as the layer share.
A different layer holds most of the induction attention in the two runs of \ReorderAttentionCrossing{} pairs.
The loss-increase share crosses one half in \ReorderLossBoth{} of these \ReorderAttentionCrossing{} pairs and the direct-logit share in \ReorderLogitBoth{}.
The loss-increase share moves less because it stays near one half where layer 3 holds nearly all of the induction attention: over the \ReorderHighShareModels{} models with a layer share of at least 0.9 its median is \ReorderHighShareLoss{}, against \ReorderHighShareLogit{} for the direct-logit share.
Removing the attention of layer 2 then still costs loss, as it would if the induction heads of layer 3 depended on the previous-token head of layer 2 (Appendix~\ref{app:ablation}).
The layer share thus describes where the induction heads and their direct effect on the output lie, and not which layer's removal costs the most.

\subsection{A probe with a varying match position}
\label{app:content-probe}

In the standard probe the earlier copy of the current token lies 50 positions back in every sequence and the attention target, the token after it, lies 49 back, so a head that attends to a fixed offset would score as an induction head.
In the second probe a prefix has $H$ distinct tokens followed by $J$ further distinct tokens, with $H$ uniform on 20 to 60 and $J$ on 0 to 40.
For each prefix we draw eight of the first $H-1$ positions. Input $k$ is the prefix followed by the token at the $k$-th drawn position, so the eight inputs differ only in their last token, and the correct key of input $k$ is the position after the $k$-th drawn position.
The probe has 256 prefixes and 2{,}048 inputs, the same for all runs, so the intervals below do not reflect the sampling error of the input set.

Let $a_h(k,j)$ be the attention of head $h$ from the last position of input $k$ to the correct key of input $j$.
The content contrast of a head, $a_h(k,k) - \frac{1}{7}\sum_{k' \ne k} a_h(k',k)$, is zero when its attention does not depend on the last token.
$K_l$ sums the mean contrast over the heads of layer $l$, and $U_l$ sums the mean of $a_h(k,k)$. The content ratio is $(K_2+K_3)/(U_2+U_3)$ and the content share is $K_3/(K_2+K_3)$.
The win rate is the fraction of inputs in which the correct key receives more attention, summed over the 16 heads of layers 2 and 3, than each of the other seven candidate keys. A rule that ignores the last token wins in at most one input of eight.

On the \VaryingMatchRuns{} final models of the functional set, the medians of the content ratio and the win rate are \VaryingMatchKappa{} and \VaryingMatchOmega{}, and the content share has a slope of \VaryingMatchAqB{} \VaryingMatchAqBci{} on the layer share of the standard probe.
We also replace the outputs of all heads of a layer by their outputs on a control input whose last token does not occur in the prefix. Layer 3's share of the resulting loss increase correlates with the layer share at $r=\VaryingMatchFqR$ \VaryingMatchFqRci{}, after excluding \VaryingMatchFqExcluded{} runs whose layer-3 increase fell more than two standard errors below zero, and its share of the direct contributions to the logit of the correct token at $r=\VaryingMatchDqR$ \VaryingMatchDqRci{}.
Replacing only the heads with an induction score of at least 0.3 on the standard probe gives a median \HeadContentIdRatio{} \HeadContentIdRatioCI{} of the loss increase from replacing all heads of the two layers, against \HeadContentRestRatio{} \HeadContentRestRatioCI{} for the remaining heads.
In the eight main-set pairs of Appendix~\ref{app:ablation}, the follow rate of the content share under the set-preserving swap is \VaryingSwapAqKeep{} \VaryingSwapAqKeepci{}.
The probe shows that attention in layers 2 and 3 depends on the identity of the last token. It does not show that the heads match that token exactly rather than tokens similar to it.

\subsection{A second corpus and an 8-layer model}
\label{app:other-models}

In the second-corpus set the final share again rises with the strongest previous-token score of layer 2 and falls with that of layer 1, and the summed previous-token score of layer 2 at step 350 again correlates with it more strongly than the share at that step does (Table~\ref{tab:estimates}).
We applied the plain swap to eight pairs in each setting, using the \SecondCorpusOrdInits{} initializations of the second-corpus set and 10 initializations of the 8-layer model.
On the second corpus we form one pair per initialization from the runs with the highest and the lowest outcome among eight, require a gap of at least 0.4, and keep the eight largest gaps of the 11 that pass.
Each 8-layer initialization has three orders and was trained on one of two machines with the same GPU model. On each machine we keep the four initializations with the largest range of the centroid and pair their two extreme runs.
The 8-layer order SD of Table~\ref{tab:scope} comes from these 10 initializations, and the variance removed by sharing 250 steps comes from forks of 16 other initializations, whose order SD is \EightForkSD{}.

\subsection{The 12-layer model}
\label{app:prefix-depth}

Each of the \TwelveInits{} initializations has \TwelveOrders{} orders of the same 7{,}000 batches.
We forked one order of each initialization, fixed by its index, at steps 250, 1{,}000 and 2{,}000, with three forks per state.
Here $V(t)$ is the variance among the parent and its three forks, averaged over initializations, and $V(0)$ the corresponding variance among the original orders.
The layer with the largest summed score differs within \DeepTopDifferent{} of the \DeepTopPairs{} pairs of orders of one initialization.
The centroid also falls as the total induction score rises ($r=\DeepTopR$ \DeepTopCI{}), so part of its spread may reflect the strength of the circuit. Restricted to heads that score at least 0.3, the order SD of the centroid is \DeepTopRestrictedSD{} layers, against \DeepTopCentroidSD{} for all heads.

\paragraph{Swapping the first 1{,}000 batches.}
For each initialization we took the two orders with the most distant final centroids, and exchanged their first 1{,}000 batches in both directions. After the donor's first 1{,}000 batches a swapped run reads the recipient's whole order with those batches left out, so that it still reads each of the 7{,}000 batches once. Two further runs per direction shuffle the exchanged prefix and keep the same later sequence.
Let $c$ and $c'$ denote the centroids of the two original runs, $u$ that of the run that reads the prefix of the second run and then continues as the first, and $v$ that of the run that reads the prefix of the first and continues as the second, with sums over initializations in
\[
 G_R=\frac{\sum(c'-c)(u-v)}{\sum(c'-c)^2}.
\]
$G_S$ is the same quantity for the shuffled prefixes, averaged over both shuffles, and $M=G_S/G_R$ is the part of the transferred contrast that survives shuffling (Table~\ref{tab:depth-swaps}).
On both devices the ordered prefix transfers the contrast between the two runs.
The intervals of $M$ lie below one on both devices, so shuffling the prefix weakens the transfer, and they include zero, so these eight pairs do not show how much of it survives.
The two devices use the same pairs and are not independent replications.

\begin{table}[!htbp]
\caption{Swaps of the first 1{,}000 batches in the 12-layer model. Brackets show 95\% intervals. Each device uses the same eight pairs.}
\label{tab:depth-swaps}
\centering
\small
\begin{tabular}{@{}lll@{}}
\toprule
Measure & L4 & RTX 4090 D \\
\midrule
$G_R$, prefix in the donor's order & \TwelveSwapLfourgain{} \TwelveSwapLfourgainCI{} & \TwelveSwapDgain{} \TwelveSwapDgainCI{} \\
$G_S$, prefix shuffled & \TwelveSwapLfourscrambled{} \TwelveSwapLfourscrambledCI{} & \TwelveSwapDscrambled{} \TwelveSwapDscrambledCI{} \\
$M = G_S/G_R$ & \TwelveSwapLfourshuffle{} \TwelveSwapLfourshuffleCI{} & \TwelveSwapDshuffle{} \TwelveSwapDshuffleCI{} \\
\bottomrule
\end{tabular}
\end{table}

\paragraph{GPU model.}
We trained both unswapped runs of all eight pairs on each device and divided the root-mean-square change between devices by $\sqrt{2}$ times the standard deviation across orders within initializations.
On the RTX 4090 D a run repeats exactly: the 16 runs repeat runs of the 12-layer set that were trained on another machine with that GPU model, and every probe readout is identical.
On the L4 it does not: two virtual machines gave different weights for the first 1{,}000 steps of one run.
The 4-layer ratio uses reruns on an RTX 4090 D of the highest-share and the lowest-share run of each initialization of the screened cohort (28 runs) against their originals on an RTX 5090, with the order SD of the main set, so the two ratios differ in devices and in the selection of runs as well as in depth.

\paragraph{Longer training and larger batches.}
We trained the \TwelveLongRuns{} runs of the 12-layer set again from their initial weights to step 28{,}000, with the first 7{,}000 batches in the same order, and compared single readouts at steps 7{,}000 and 28{,}000.
Their probe readouts up to step 7{,}000 are identical to those of the original runs, and at step 7{,}000 the single readout gives an order SD of \TwelveLongOrderSDSevenThousand{}, the same as the averaged final scores used elsewhere.
The learning rate stays at its peak until step 19{,}240, follows a cosine decay to one tenth of the peak at step 24{,}000 and stays there, so the ratio mixes the effect of the lower learning rate with that of longer training.
Each further block of 7{,}000 batches is permuted on its own, and all runs have read the same batches at the end of each block.
For the larger batches each run reads the first 40{,}000 batches of the shared pool in 2{,}500 groups of 16 consecutive batches, the groups permuted with the seed of the corresponding standard order, which gives 2{,}500 updates over 5.7 times as many tokens.
We probed every 50 steps and averaged each head's five scores at 250-step intervals from step 1{,}500 through step 2{,}500.
The ratio of the order SD to that of the standard runs has a bootstrap interval of \TwelveBatchBoot{}, which resamples initializations and keeps the two batch sizes of an initialization together. An $F(40,40)$ reference interval, which treats the two variances as independent, is \TwelveBatchF{} and includes one.
For the \PublicDataOrderRuns{} public Pythia-160M runs with a common initialization and different data seeds, we applied the same probe to the final checkpoints and computed the standard deviation of the centroid across runs.

\subsection{Other schedules and layer-specific learning rates}
\label{app:moved}

\paragraph{Warmup and learning rate.}
With a warmup of 800 steps, on 12 initializations, sharing the first 250 steps removes \ScheduleWfixed{} \ScheduleWfixedci{} of the order variance, almost as much as sharing the first 500 (\ScheduleWaligned{}), by which step the cumulative learning rate is 1.04 times that of the standard schedule at step 250.
With the learning rate halved, sharing the first 250 steps removes \ScheduleHfixed{} and sharing the first 400, the step of equal cumulative learning rate, removes \ScheduleHaligned{}.
Under the longer warmup the first 250 steps receive about a quarter of the cumulative learning rate of the standard schedule and still remove most of the order variance, against \MainSetFrac{} in the standard schedule, whose runs used another GPU model.
In this one variant, then, the cumulative learning rate alone does not set the step by which the later order has almost stopped mattering.
Under the halved rate, steps 250 and 400 remove too similar a fraction to separate the number of steps from the cumulative learning rate.

\paragraph{Layer-specific learning rates.}
An attention head writes through the product of its output and value matrices. For 250 steps, one arm trains the output matrix of layer 3 at twice the base learning rate and its value matrix at half, with the reverse in layer 2, and the second arm exchanges the two layers. The weight decay of these matrices is divided by the same factors, and all other steps use the base settings.
The comparison uses \LayerRateInits{} new initializations, each with one batch order shared by both arms.
The final layer share of the first arm exceeds that of the second by \LayerRateFirstD{} \LayerRateFirstCI{} when the 250 steps start at step 1 (positive in \LayerRateFirstPos{} initializations), by \LayerRateSecondD{} \LayerRateSecondCI{} from step 251 (positive in \LayerRateSecondPos{}), by \LayerRateThirdD{} \LayerRateThirdCI{} from step 1{,}001 and by \LayerRateFourthD{} \LayerRateFourthCI{} from step 3{,}001.
The 250 steps that start at step 1 include the 200 warmup steps and therefore receive 60\% of the cumulative learning rate of a later stretch of 250 steps.

\end{document}

%% file: metrics.tex
\newcommand{\SecondGpuRms}{\ensuremath{0.013}}
\newcommand{\FixedPrefixShuffleRmsCI}{\ensuremath{[0.17, 0.26]}}
\newcommand{\FixedPrefixIndependentRms}{\ensuremath{0.25}}
\newcommand{\FixedPrefixIndependentRmsCI}{\ensuremath{[0.21, 0.28]}}
\newcommand{\ExchangeTwoFiftyExchangeRms}{\ensuremath{0.257}}
\newcommand{\ExchangeTwoFiftyNoiseRms}{\ensuremath{0.047}}
\newcommand{\ExchangeTwoFiftyRmsGap}{\ensuremath{0.210}}
\newcommand{\ExchangeTwoFiftyRmsGapCI}{\ensuremath{[0.124, 0.295]}}
\newcommand{\MainSetFracPct}{\ensuremath{97}}
\newcommand{\EarlyTwoFiftyPct}{\ensuremath{4}}
\newcommand{\MainSetFracOneFifty}{\ensuremath{0.91}}
\newcommand{\MainSetLossSlope}{\ensuremath{-0.280}}
\newcommand{\MainSetLossSlopeCI}{\ensuremath{[-0.573, 0.038]}}
\newcommand{\MainSetSD}{\ensuremath{0.19}}
\newcommand{\MainSetFrac}{\ensuremath{0.97}}
\newcommand{\MainSetFracci}{\ensuremath{[0.94, 0.99]}}
\newcommand{\SecondGpuDiff}{\ensuremath{0.006}}
\newcommand{\SecondCorpusEarly}{\ensuremath{0.91}}
\newcommand{\SecondCorpusEarlyci}{\ensuremath{[0.83, 0.97]}}
\newcommand{\SecondCorpusOrdInits}{\ensuremath{16}}
\newcommand{\EightSwapEarly}{\ensuremath{1.03}}
\newcommand{\EightSwapEarlyci}{\ensuremath{[1.00, 1.05]}}
\newcommand{\EightSwapSD}{\ensuremath{0.32}}
\newcommand{\EightSwapSDci}{\ensuremath{[0.26, 0.37]}}
\newcommand{\EightForkSD}{\ensuremath{0.25}}
\newcommand{\ScheduleWfixed}{\ensuremath{0.93}}
\newcommand{\ScheduleWfixedci}{\ensuremath{[0.87, 0.98]}}
\newcommand{\EarlyTwoFifty}{\ensuremath{0.04}}
\newcommand{\StatePartsAttn}{\ensuremath{0.54}}
\newcommand{\StatePartsAttnci}{\ensuremath{[0.40, 0.70]}}
\newcommand{\StatePartsFull}{\ensuremath{0.99}}
\newcommand{\VaryingMatchKappa}{\ensuremath{0.92}}
\newcommand{\VaryingMatchOmega}{\ensuremath{0.95}}
\newcommand{\VaryingMatchAqR}{\ensuremath{0.992}}
\newcommand{\VaryingMatchAqRci}{\ensuremath{[0.987, 0.995]}}
\newcommand{\VaryingMatchAqB}{\ensuremath{1.038}}
\newcommand{\VaryingMatchAqBci}{\ensuremath{[1.000, 1.075]}}
\newcommand{\VaryingMatchFqR}{\ensuremath{0.892}}
\newcommand{\VaryingMatchFqRci}{\ensuremath{[0.825, 0.934]}}
\newcommand{\VaryingMatchDqR}{\ensuremath{0.959}}
\newcommand{\VaryingMatchDqRci}{\ensuremath{[0.938, 0.974]}}
\newcommand{\VaryingMatchFqExcluded}{\ensuremath{22}}
\newcommand{\VaryingMatchRuns}{\ensuremath{192}}
\newcommand{\VaryingSwapAqKeep}{\ensuremath{1.00}}
\newcommand{\VaryingSwapAqKeepci}{\ensuremath{[0.98, 1.01]}}
\newcommand{\FunctionalSetAblR}{\ensuremath{0.891}}
\newcommand{\FunctionalSetAblRci}{\ensuremath{[0.821, 0.935]}}
\newcommand{\FunctionalSetDlaR}{\ensuremath{0.962}}
\newcommand{\FunctionalSetDlaRci}{\ensuremath{[0.942, 0.975]}}
\newcommand{\FunctionalSetRuns}{\ensuremath{192}}
\newcommand{\FunctionalSetExcluded}{\ensuremath{8}}
\newcommand{\FunctionalSetSensShareR}{\ensuremath{0.891}}
\newcommand{\WrittenDdir}{\ensuremath{0.53}}
\newcommand{\WrittenDdirci}{\ensuremath{[0.42, 0.64]}}
\newcommand{\WrittenDrand}{\ensuremath{-0.18}}
\newcommand{\WrittenDrandci}{\ensuremath{[-0.24, -0.12]}}
\newcommand{\WeightControlInits}{\ensuremath{32}}
\newcommand{\WeightSwapLate}{\ensuremath{0.926}}
\newcommand{\WeightSwapLateCI}{\ensuremath{[0.802, 1.003]}}
\newcommand{\WeightNoiseLate}{\ensuremath{0.065}}
\newcommand{\WeightNoiseLateCI}{\ensuremath{[0.011, 0.128]}}
\newcommand{\WeightSwapEarly}{\ensuremath{0.662}}
\newcommand{\WeightSwapEarlyCI}{\ensuremath{[0.466, 0.860]}}
\newcommand{\WeightNoiseEarly}{\ensuremath{0.193}}
\newcommand{\WeightNoiseEarlyCI}{\ensuremath{[-0.017, 0.394]}}
\newcommand{\TransferSetTau}{\ensuremath{0.65}}
\newcommand{\TransferSetTauci}{\ensuremath{[0.44, 0.95]}}
\newcommand{\TransferSetP}{\ensuremath{1.00}}
\newcommand{\TransferSetPci}{\ensuremath{[0.95, 1.04]}}
\newcommand{\FixedPrefixSlopeR}{\ensuremath{0.99}}
\newcommand{\FixedPrefixSlopeRci}{\ensuremath{[0.89, 1.08]}}
\newcommand{\FixedPrefixSlopeS}{\ensuremath{0.09}}
\newcommand{\FixedPrefixSlopeSci}{\ensuremath{[-0.08, 0.29]}}
\newcommand{\FixedPrefixRms}{\ensuremath{0.22}}
\newcommand{\MainSetForkOneFifty}{\ensuremath{150}}
\newcommand{\TransferSetPairs}{\ensuremath{160}}
\newcommand{\StatePartsPairs}{\ensuremath{8}}
\newcommand{\StatePartsDirections}{\ensuremath{16}}
\newcommand{\StatePartsFullCI}{\ensuremath{[0.978, 1.002]}}
\newcommand{\StatePartsAdam}{\ensuremath{0.014}}
\newcommand{\StatePartsAdamCI}{\ensuremath{[0.005, 0.024]}}
\newcommand{\WeightsOnlyFullF}{\ensuremath{0.947}}
\newcommand{\WeightsOnlySecondDirections}{\ensuremath{8}}
\newcommand{\WeightsOnlyFirstFiveF}{\ensuremath{0.982}}
\newcommand{\WeightsOnlyFiveF}{\ensuremath{0.484}}
\newcommand{\WeightsOnlySecondPairs}{\ensuremath{4}}
\newcommand{\TwelveOrderSD}{\ensuremath{0.295}}
\newcommand{\TwelveOrderSDci}{\ensuremath{[0.242, 0.377]}}
\newcommand{\TwelveInits}{\ensuremath{8}}
\newcommand{\TwelveOrders}{\ensuremath{6}}
\newcommand{\TwelveRuns}{\ensuremath{48}}
\newcommand{\TwelveParents}{\ensuremath{8}}
\newcommand{\TwelveRtwofifty}{\ensuremath{0.394}}
\newcommand{\TwelveRtwofiftyci}{\ensuremath{[0.185, 0.547]}}
\newcommand{\TwelveFixedtwofiftyPct}{\ensuremath{61}}
\newcommand{\TwelveRthousand}{\ensuremath{0.050}}
\newcommand{\TwelveRthousandci}{\ensuremath{[0.012, 0.108]}}
\newcommand{\TwelveFixedthousandPct}{\ensuremath{95}}
\newcommand{\TwelveRtwothousand}{\ensuremath{0.007}}
\newcommand{\TwelveRtwothousandci}{\ensuremath{[0.005, 0.011]}}
\newcommand{\PublicDataOrderSD}{\ensuremath{0.057}}
\newcommand{\PublicDataOrderRuns}{\ensuremath{4}}
\newcommand{\TwelveBatchRatio}{\ensuremath{0.748}}
\newcommand{\TwelveBatchBoot}{\ensuremath{[0.702, 0.852]}}
\newcommand{\TwelveBatchF}{\ensuremath{[0.546, 1.025]}}
\newcommand{\TwelveBatchSDShort}{\ensuremath{0.22}}
\newcommand{\TwelveLongOrderSDSevenThousand}{\ensuremath{0.295}}
\newcommand{\TwelveLongOrderSDTwentyEightThousandShort}{\ensuremath{0.26}}
\newcommand{\TwelveLongRho}{\ensuremath{0.89}}
\newcommand{\TwelveLongRhoBootci}{\ensuremath{[0.80, 1.01]}}
\newcommand{\TwelveLongRuns}{\ensuremath{48}}
\newcommand{\LayerRateInits}{\ensuremath{16}}
\newcommand{\WrittenWriteInits}{\ensuremath{10}}
\newcommand{\WrittenWriteStates}{\ensuremath{20}}
\newcommand{\WrittenThreeDominant}{\ensuremath{19}}
\newcommand{\WrittenTwoDominant}{\ensuremath{20}}
\newcommand{\WrittenOrigThreeDominant}{\ensuremath{7}}
\newcommand{\WrittenHeadEnd}{\ensuremath{0.745}}
\newcommand{\WideParamsMillions}{\ensuremath{350}}
\newcommand{\SecondGpuDiffCI}{\ensuremath{[0.003, 0.011]}}
\newcommand{\WeightsOnlyThreeF}{\ensuremath{0.416}}
\newcommand{\StatePartsOtherMax}{\ensuremath{0.12}}
\newcommand{\ScheduleWaligned}{\ensuremath{0.94}}
\newcommand{\ScheduleHfixed}{\ensuremath{0.92}}
\newcommand{\ScheduleHaligned}{\ensuremath{0.98}}
\newcommand{\LayerRateFirstD}{\ensuremath{0.218}}
\newcommand{\LayerRateFirstCI}{\ensuremath{[0.097, 0.343]}}
\newcommand{\LayerRateFirstPos}{\ensuremath{10}}
\newcommand{\LayerRateSecondD}{\ensuremath{0.129}}
\newcommand{\LayerRateSecondCI}{\ensuremath{[0.082, 0.179]}}
\newcommand{\LayerRateSecondPos}{\ensuremath{16}}
\newcommand{\LayerRateThirdD}{\ensuremath{0.006}}
\newcommand{\LayerRateThirdCI}{\ensuremath{[0.004, 0.009]}}
\newcommand{\LayerRateFourthD}{\ensuremath{0.001}}
\newcommand{\LayerRateFourthCI}{\ensuremath{[-0.0002, 0.0024]}}
\newcommand{\HeldoutInits}{\ensuremath{16}}
\newcommand{\HeldoutRuns}{\ensuremath{64}}
\newcommand{\HeldoutCleanDiff}{\ensuremath{0.0035}}
\newcommand{\HeldoutBaseLoss}{\ensuremath{2.76}}
\newcommand{\HeldoutMeanRise}{\ensuremath{0.47}}
\newcommand{\HeldoutAblCost}{\ensuremath{0.127}}
\newcommand{\HeldoutAblCostci}{\ensuremath{[0.041, 0.209]}}
\newcommand{\HeldoutAblPos}{\ensuremath{12}}
\newcommand{\HeldoutAblSeen}{\ensuremath{0.290}}
\newcommand{\HeldoutAblSeenci}{\ensuremath{[0.107, 0.464]}}
\newcommand{\HeldoutSeenPct}{\ensuremath{48}}
\newcommand{\HeldoutAblUnseenLtwo}{\ensuremath{0.018}}
\newcommand{\HeldoutAblUnseenLtwoci}{\ensuremath{[-0.014, 0.051]}}
\newcommand{\HeldoutAblUnseenLthree}{\ensuremath{-0.022}}
\newcommand{\HeldoutAblUnseenLthreeci}{\ensuremath{[-0.047, 0.006]}}
\newcommand{\SecondGpuCardRatio}{\ensuremath{0.049}}
\newcommand{\TwelveSwapCardRatio}{\ensuremath{0.443}}
\newcommand{\TwelveSwapLfourgain}{\ensuremath{1.031}}
\newcommand{\TwelveSwapLfourgainCI}{\ensuremath{[0.933, 1.121]}}
\newcommand{\TwelveSwapLfourscrambled}{\ensuremath{0.316}}
\newcommand{\TwelveSwapLfourscrambledCI}{\ensuremath{[-0.261, 0.899]}}
\newcommand{\TwelveSwapLfourshuffle}{\ensuremath{0.306}}
\newcommand{\TwelveSwapLfourshuffleCI}{\ensuremath{[-0.248, 0.927]}}
\newcommand{\TwelveSwapDgain}{\ensuremath{1.039}}
\newcommand{\TwelveSwapDgainCI}{\ensuremath{[0.972, 1.113]}}
\newcommand{\TwelveSwapDscrambled}{\ensuremath{0.127}}
\newcommand{\TwelveSwapDscrambledCI}{\ensuremath{[-0.250, 0.509]}}
\newcommand{\TwelveSwapDshuffle}{\ensuremath{0.122}}
\newcommand{\TwelveSwapDshuffleCI}{\ensuremath{[-0.239, 0.503]}}
\newcommand{\EightForkRemovedPct}{\ensuremath{97}}
\newcommand{\EightForkRemovedPctCI}{\ensuremath{[93, 98]}}
\newcommand{\MainOrderFraction}{\ensuremath{0.35}}
\newcommand{\MainOrderFractionCI}{\ensuremath{[0.21, 0.56]}}
\newcommand{\TransferOrderFraction}{\ensuremath{0.30}}
\newcommand{\TransferOrderFractionCI}{\ensuremath{[0.21, 0.44]}}
\newcommand{\FunctionalOrderFraction}{\ensuremath{0.24}}
\newcommand{\FunctionalOrderFractionCI}{\ensuremath{[0.14, 0.40]}}
\newcommand{\FunctionalPrevTwo}{\ensuremath{0.78}}
\newcommand{\FunctionalPrevTwoCI}{\ensuremath{[0.67, 0.85]}}
\newcommand{\FunctionalPrevOne}{\ensuremath{-0.53}}
\newcommand{\FunctionalPrevOneCI}{\ensuremath{[-0.65, -0.39]}}
\newcommand{\FunctionalEarlyPrev}{\ensuremath{0.33}}
\newcommand{\FunctionalEarlyPrevCI}{\ensuremath{[0.15, 0.49]}}
\newcommand{\FunctionalEarlyShare}{\ensuremath{0.09}}
\newcommand{\FunctionalEarlyShareCI}{\ensuremath{[-0.06, 0.24]}}
\newcommand{\FunctionalEarlyLead}{\ensuremath{0.24}}
\newcommand{\FunctionalEarlyLeadCI}{\ensuremath{[0.04, 0.41]}}
\newcommand{\EnglishOrderFraction}{\ensuremath{0.55}}
\newcommand{\EnglishOrderFractionCI}{\ensuremath{[0.32, 0.84]}}
\newcommand{\EnglishPrevTwo}{\ensuremath{0.85}}
\newcommand{\EnglishPrevTwoCI}{\ensuremath{[0.77, 0.91]}}
\newcommand{\EnglishPrevOne}{\ensuremath{-0.85}}
\newcommand{\EnglishPrevOneCI}{\ensuremath{[-0.92, -0.73]}}
\newcommand{\EnglishEarlyLead}{\ensuremath{0.43}}
\newcommand{\EnglishEarlyLeadCI}{\ensuremath{[0.21, 0.64]}}
\newcommand{\TwelveOrderFraction}{\ensuremath{0.77}}
\newcommand{\TwelveOrderFractionCI}{\ensuremath{[0.63, 1.00]}}
\newcommand{\EnglishOrderSD}{\ensuremath{0.27}}
\newcommand{\ScreenedModels}{\ensuremath{112}}
\newcommand{\ScreenedInits}{\ensuremath{14}}
\newcommand{\UnscreenedMovement}{\ensuremath{0.77}}
\newcommand{\UnscreenedMovementCI}{\ensuremath{[0.65, 0.86]}}
\newcommand{\UnscreenedMovementModels}{\ensuremath{129}}
\newcommand{\ScreenedMovement}{\ensuremath{0.83}}
\newcommand{\ScreenedMovementCI}{\ensuremath{[0.73, 0.91]}}
\newcommand{\ScreenedMovementModels}{\ensuremath{86}}
\newcommand{\ScreenedHighModels}{\ensuremath{21}}
\newcommand{\ScreenedLowModels}{\ensuremath{33}}
\newcommand{\ScreenedHighPtwoShort}{\ensuremath{0.69}}
\newcommand{\ScreenedLowPoneShort}{\ensuremath{0.72}}
\newcommand{\TopHeadEarlyRuns}{\ensuremath{192}}
\newcommand{\TopHeadEarlyZeroLayer}{\ensuremath{159}}
\newcommand{\TopHeadEarlyTwoLayer}{\ensuremath{7}}
\newcommand{\TopHeadEarlyThreeLayer}{\ensuremath{26}}
\newcommand{\TopHeadEarlyInitMedian}{\ensuremath{0.015}}
\newcommand{\TopHeadEarlyTwoFiftyMedian}{\ensuremath{0.015}}
\newcommand{\TopHeadEarlyTwoFiftyMax}{\ensuremath{0.029}}
\newcommand{\TopHeadEarlyLastMedian}{\ensuremath{0.77}}
\newcommand{\PrefixRatioValue}{\ensuremath{0.888}}
\newcommand{\PrefixRatioCI}{\ensuremath{[0.703, 1.074]}}
\newcommand{\MajorityFlipShuffleCount}{\ensuremath{7}}
\newcommand{\MajorityFlipShufflePairs}{\ensuremath{32}}
\newcommand{\MajorityFlipIndependentCount}{\ensuremath{104}}
\newcommand{\MajorityFlipIndependentPairs}{\ensuremath{480}}
\newcommand{\UpstreamTwoModels}{\ensuremath{59}}
\newcommand{\UpstreamTwoPreviousMedian}{\ensuremath{0.826}}
\newcommand{\UpstreamTwoPreviousCI}{\ensuremath{[0.665, 0.854]}}
\newcommand{\UpstreamTwoControlMedian}{\ensuremath{0.022}}
\newcommand{\UpstreamTwoControlCI}{\ensuremath{[0.015, 0.029]}}
\newcommand{\DeepTopDifferent}{\ensuremath{67}}
\newcommand{\DeepTopPairs}{\ensuremath{120}}
\newcommand{\DeepTopR}{\ensuremath{-0.509}}
\newcommand{\DeepTopCI}{\ensuremath{[-0.704, -0.146]}}
\newcommand{\DeepTopCentroidSD}{\ensuremath{0.295}}
\newcommand{\DeepTopRestrictedSD}{\ensuremath{0.428}}
\newcommand{\WriteEarlyDirectedRuns}{\ensuremath{40}}
\newcommand{\WriteEarlyDirectedThreeHundredMedian}{\ensuremath{0.08}}
\newcommand{\WriteEarlyDirectedThreeHundredMax}{\ensuremath{0.10}}
\newcommand{\WriteEarlyDirectedFiveHundredMax}{\ensuremath{0.22}}
\newcommand{\HeadContentIdRatio}{\ensuremath{0.965}}
\newcommand{\HeadContentIdRatioCI}{\ensuremath{[0.928, 0.980]}}
\newcommand{\HeadContentRestRatio}{\ensuremath{0.026}}
\newcommand{\HeadContentRestRatioCI}{\ensuremath{[0.012, 0.054]}}
\newcommand{\HeadPairsCountsDiffer}{\ensuremath{27}}
\newcommand{\HeadPairsLayerSet}{\ensuremath{13}}
\newcommand{\HeadPairsSame}{\ensuremath{5}}
\newcommand{\HeadPairsCountsDifferLow}{\ensuremath{24}}
\newcommand{\HeadPairsCountsDifferHigh}{\ensuremath{23}}
\newcommand{\HeadPairsIndependentCountsDiffer}{\ensuremath{337}}
\newcommand{\HeadPairsIndependentLayerSet}{\ensuremath{203}}
\newcommand{\HeldoutHeadsInduction}{\ensuremath{0.100}}
\newcommand{\HeldoutHeadsInductionCI}{\ensuremath{[0.023, 0.182]}}
\newcommand{\HeldoutHeadsRest}{\ensuremath{-0.053}}
\newcommand{\HeldoutHeadsRestCI}{\ensuremath{[-0.114, 0.005]}}
\newcommand{\HeldoutHeadsInductionSeen}{\ensuremath{0.237}}
\newcommand{\HeldoutHeadsInductionSeenCI}{\ensuremath{[0.069, 0.409]}}
\newcommand{\HeldoutHeadsRestSeen}{\ensuremath{-0.065}}
\newcommand{\HeldoutHeadsRestSeenCI}{\ensuremath{[-0.157, 0.022]}}
\newcommand{\HeldoutHeadsInductionPos}{\ensuremath{11}}
\newcommand{\HeldoutHeadsModels}{\ensuremath{33}}
\newcommand{\HeldoutPairSlope}{\ensuremath{0.51}}
\newcommand{\HeldoutPairSlopeCI}{\ensuremath{[0.40, 0.60]}}
\newcommand{\HeldoutPairR}{\ensuremath{0.93}}
\newcommand{\HeldoutPairRCI}{\ensuremath{[0.83, 0.97]}}
\newcommand{\HeldoutPairSame}{\ensuremath{28}}
\newcommand{\HeldoutPairLarge}{\ensuremath{19}}
\newcommand{\HeldoutPairLargeSame}{\ensuremath{18}}
\newcommand{\HeldoutPairSeenSlope}{\ensuremath{1.14}}
\newcommand{\HeldoutPairSeenSlopeCI}{\ensuremath{[0.93, 1.29]}}
\newcommand{\HeldoutPairSeenSame}{\ensuremath{29}}
\newcommand{\UnselectedPairs}{\ensuremath{32}}
\newcommand{\UnselectedRuns}{\ensuremath{64}}
\newcommand{\UnselectedShareRms}{\ensuremath{0.012}}
\newcommand{\UnselectedSame}{\ensuremath{25}}
\newcommand{\UnselectedSmall}{\ensuremath{6}}
\newcommand{\UnselectedSlope}{\ensuremath{0.36}}
\newcommand{\UnselectedSlopeCI}{\ensuremath{[0.22, 0.48]}}
\newcommand{\UnselectedR}{\ensuremath{0.78}}
\newcommand{\UnselectedRCI}{\ensuremath{[0.58, 0.90]}}
\newcommand{\UnselectedSeenSlope}{\ensuremath{0.83}}
\newcommand{\UnselectedSeenSlopeCI}{\ensuremath{[0.59, 1.05]}}
\newcommand{\UnselectedSeenSame}{\ensuremath{27}}
\newcommand{\UnselectedCleanDiff}{\ensuremath{0.0040}}
\newcommand{\RandomBatchRuns}{\ensuremath{64}}
\newcommand{\RandomBatchWeakRuns}{\ensuremath{4}}
\newcommand{\RandomBatchPairs}{\ensuremath{29}}
\newcommand{\RandomBatchRms}{\ensuremath{0.20}}
\newcommand{\RandomBatchRmsCI}{\ensuremath{[0.15, 0.25]}}
\newcommand{\RandomBatchLarge}{\ensuremath{15}}
\newcommand{\RandomBatchFlip}{\ensuremath{5}}
\newcommand{\RandomBatchConsecutiveRms}{\ensuremath{0.21}}
\newcommand{\RandomBatchConsecutiveRmsCI}{\ensuremath{[0.17, 0.25]}}
\newcommand{\RandomBatchConsecutiveLarge}{\ensuremath{16}}
\newcommand{\RandomBatchConsecutiveFlip}{\ensuremath{7}}
\newcommand{\RandomBatchRatio}{\ensuremath{0.945}}
\newcommand{\RandomBatchRatioCI}{\ensuremath{[0.712, 1.213]}}
\newcommand{\RandomBatchAllRms}{\ensuremath{0.19}}
\newcommand{\RandomBatchAllConsecutiveRms}{\ensuremath{0.21}}
\newcommand{\RandomBatchAllRatio}{\ensuremath{0.897}}
\newcommand{\RandomBatchAllRatioCI}{\ensuremath{[0.669, 1.163]}}
\newcommand{\RandomBatchWeakLow}{\ensuremath{1.64}}
\newcommand{\RandomBatchWeakHigh}{\ensuremath{1.68}}
\newcommand{\RandomBatchFloor}{\ensuremath{1.71}}
\newcommand{\WriteInstantDirectedBeforeMedian}{\ensuremath{0.005}}
\newcommand{\WriteInstantDirectedBeforePrevious}{\ensuremath{0.059}}
\newcommand{\WriteInstantDirectedAfterMedian}{\ensuremath{0.157}}
\newcommand{\WriteInstantDirectedAfterMax}{\ensuremath{0.174}}
\newcommand{\WriteInstantDirectedAfterPrevious}{\ensuremath{0.572}}
\newcommand{\WriteInstantRandomAfterMax}{\ensuremath{0.020}}
\newcommand{\SwapUpstreamWeights}{\ensuremath{48}}
\newcommand{\SwapUpstreamKeepPairs}{\ensuremath{6}}
\newcommand{\SwapUpstreamKeepDirections}{\ensuremath{12}}
\newcommand{\SwapUpstreamKeepMean}{\ensuremath{0.921}}
\newcommand{\SwapUpstreamKeepCI}{\ensuremath{[0.819, 1.011]}}
\newcommand{\SwapUpstreamPlainDirections}{\ensuremath{12}}
\newcommand{\SwapUpstreamPlainMean}{\ensuremath{0.859}}
\newcommand{\SwapUpstreamPlainCI}{\ensuremath{[0.605, 1.013]}}
\newcommand{\SwapUpstreamKeepOppositePairs}{\ensuremath{2}}
\newcommand{\SwapUpstreamLayerThreeBelow}{\ensuremath{10}}
\newcommand{\SwapUpstreamKeepAllMean}{\ensuremath{0.901}}
\newcommand{\SwapUpstreamKeepAllCI}{\ensuremath{[0.794, 0.991]}}
\newcommand{\SwapUpstreamLayerKeepPooled}{\ensuremath{1.001}}
\newcommand{\SwapUpstreamLayerKeepPooledCI}{\ensuremath{[0.990, 1.015]}}
\newcommand{\SwapUpstreamKeepPooled}{\ensuremath{1.001}}
\newcommand{\SwapUpstreamKeepPooledCI}{\ensuremath{[0.974, 1.018]}}
\newcommand{\SwapFunctionLossKeepPooled}{\ensuremath{0.989}}
\newcommand{\SwapFunctionLossKeepPooledCI}{\ensuremath{[0.966, 1.021]}}
\newcommand{\SwapFunctionLogitKeepPooled}{\ensuremath{0.995}}
\newcommand{\SwapFunctionLogitKeepPooledCI}{\ensuremath{[0.976, 1.018]}}
\newcommand{\WrittenDrandqk}{\ensuremath{-0.17}}
\newcommand{\WrittenDrandqkci}{\ensuremath{[-0.23, -0.11]}}
\newcommand{\LateMassMainPct}{\ensuremath{97}}
\newcommand{\LateMassEnglishPct}{\ensuremath{88}}
\newcommand{\GridScreenedOther}{\ensuremath{58}}
\newcommand{\GridScreenedHighModels}{\ensuremath{21}}
\newcommand{\GridScreenedHighInits}{\ensuremath{9}}
\newcommand{\GridScreenedHighPtwo}{\ensuremath{0.695}}
\newcommand{\GridScreenedHighPtwoCI}{\ensuremath{[0.668, 0.728]}}
\newcommand{\GridScreenedHighCtwo}{\ensuremath{0.040}}
\newcommand{\GridScreenedHighCtwoCI}{\ensuremath{[0.031, 0.062]}}
\newcommand{\GridScreenedHighPone}{\ensuremath{0.136}}
\newcommand{\GridScreenedHighPoneCI}{\ensuremath{[0.110, 0.165]}}
\newcommand{\GridScreenedHighCone}{\ensuremath{0.010}}
\newcommand{\GridScreenedHighConeCI}{\ensuremath{[-0.001, 0.052]}}
\newcommand{\GridScreenedLowModels}{\ensuremath{33}}
\newcommand{\GridScreenedLowInits}{\ensuremath{14}}
\newcommand{\GridScreenedLowPtwo}{\ensuremath{0.071}}
\newcommand{\GridScreenedLowPtwoCI}{\ensuremath{[0.055, 0.094]}}
\newcommand{\GridScreenedLowCtwo}{\ensuremath{0.458}}
\newcommand{\GridScreenedLowCtwoCI}{\ensuremath{[0.388, 0.519]}}
\newcommand{\GridScreenedLowPone}{\ensuremath{0.721}}
\newcommand{\GridScreenedLowPoneCI}{\ensuremath{[0.679, 0.759]}}
\newcommand{\GridScreenedLowCone}{\ensuremath{0.036}}
\newcommand{\GridScreenedLowConeCI}{\ensuremath{[0.022, 0.048]}}
\newcommand{\GridFunctionalOther}{\ensuremath{97}}
\newcommand{\GridFunctionalHighModels}{\ensuremath{41}}
\newcommand{\GridFunctionalHighInits}{\ensuremath{13}}
\newcommand{\GridFunctionalHighPtwo}{\ensuremath{0.700}}
\newcommand{\GridFunctionalHighPtwoCI}{\ensuremath{[0.653, 0.738]}}
\newcommand{\GridFunctionalHighCtwo}{\ensuremath{0.033}}
\newcommand{\GridFunctionalHighCtwoCI}{\ensuremath{[0.028, 0.044]}}
\newcommand{\GridFunctionalHighPone}{\ensuremath{0.133}}
\newcommand{\GridFunctionalHighPoneCI}{\ensuremath{[0.092, 0.148]}}
\newcommand{\GridFunctionalHighCone}{\ensuremath{-0.001}}
\newcommand{\GridFunctionalHighConeCI}{\ensuremath{[-0.006, 0.008]}}
\newcommand{\GridFunctionalLowModels}{\ensuremath{54}}
\newcommand{\GridFunctionalLowInits}{\ensuremath{21}}
\newcommand{\GridFunctionalLowPtwo}{\ensuremath{0.068}}
\newcommand{\GridFunctionalLowPtwoCI}{\ensuremath{[0.059, 0.079]}}
\newcommand{\GridFunctionalLowCtwo}{\ensuremath{0.495}}
\newcommand{\GridFunctionalLowCtwoCI}{\ensuremath{[0.450, 0.566]}}
\newcommand{\GridFunctionalLowPone}{\ensuremath{0.722}}
\newcommand{\GridFunctionalLowPoneCI}{\ensuremath{[0.699, 0.747]}}
\newcommand{\GridFunctionalLowCone}{\ensuremath{0.039}}
\newcommand{\GridFunctionalLowConeCI}{\ensuremath{[0.032, 0.051]}}
\newcommand{\GridFunctionalStrong}{\ensuremath{132}}
\newcommand{\GridScreenedLowControlInduction}{\ensuremath{33}}
\newcommand{\GridFunctionalLowControlInduction}{\ensuremath{54}}
\newcommand{\WriteRestShare}{\ensuremath{-0.14}}
\newcommand{\WriteRestShareCI}{\ensuremath{[-0.29, 0.00]}}
\newcommand{\WriteRestLayerThree}{\ensuremath{0.08}}
\newcommand{\WriteRestLayerThreeCI}{\ensuremath{[0.03, 0.13]}}
\newcommand{\WriteRestLayerTwo}{\ensuremath{0.29}}
\newcommand{\WriteRestLayerTwoCI}{\ensuremath{[0.09, 0.50]}}
\newcommand{\WriteRestSharePositive}{\ensuremath{11}}
\newcommand{\EarlyTwoFiftyShare}{\ensuremath{-0.08}}
\newcommand{\EarlyTwoFiftyShareCI}{\ensuremath{[-0.22, 0.07]}}
\newcommand{\EarlyTwoFiftyTopShare}{\ensuremath{-0.03}}
\newcommand{\EarlyTwoFiftyTopShareCI}{\ensuremath{[-0.16, 0.10]}}
\newcommand{\EarlyTwoFiftyPrevSum}{\ensuremath{0.29}}
\newcommand{\EarlyTwoFiftyPrevSumCI}{\ensuremath{[0.10, 0.45]}}
\newcommand{\EarlyTwoFiftyPrevMax}{\ensuremath{0.29}}
\newcommand{\EarlyTwoFiftyPrevMaxCI}{\ensuremath{[0.09, 0.45]}}
\newcommand{\EarlyThreeFiftyShare}{\ensuremath{0.09}}
\newcommand{\EarlyThreeFiftyShareCI}{\ensuremath{[-0.06, 0.24]}}
\newcommand{\EarlyThreeFiftyTopShare}{\ensuremath{0.05}}
\newcommand{\EarlyThreeFiftyTopShareCI}{\ensuremath{[-0.10, 0.20]}}
\newcommand{\EarlyThreeFiftyPrevSum}{\ensuremath{0.33}}
\newcommand{\EarlyThreeFiftyPrevSumCI}{\ensuremath{[0.15, 0.49]}}
\newcommand{\EarlyThreeFiftyPrevMax}{\ensuremath{0.28}}
\newcommand{\EarlyThreeFiftyPrevMaxCI}{\ensuremath{[0.10, 0.42]}}
\newcommand{\HeldoutOrderedGap}{\ensuremath{0.14}}
\newcommand{\HeldoutOrderedGapCI}{\ensuremath{[0.09, 0.21]}}
\newcommand{\HeldoutShuffledGap}{\ensuremath{0.02}}
\newcommand{\HeldoutShuffledGapCI}{\ensuremath{[-0.05, 0.08]}}
\newcommand{\HeldoutOrderedGapPos}{\ensuremath{15}}
\newcommand{\ReorderUpstreamContrast}{\ensuremath{0.11}}
\newcommand{\ReorderUpstreamContrastCI}{\ensuremath{[-0.22, 0.46]}}
\newcommand{\ReorderShareContrast}{\ensuremath{0.28}}
\newcommand{\ReorderShareContrastCI}{\ensuremath{[0.14, 0.42]}}
\newcommand{\ReorderStrongInits}{\ensuremath{6}}
\newcommand{\ReorderStrongModels}{\ensuremath{45}}
\newcommand{\ReorderShareDependence}{\ensuremath{0.75}}
\newcommand{\ReorderShareDependenceCI}{\ensuremath{[0.50, 0.87]}}
\newcommand{\ReorderFunctionPairs}{\ensuremath{32}}
\newcommand{\ReorderAttentionCrossing}{\ensuremath{9}}
\newcommand{\ReorderLossSlope}{\ensuremath{0.65}}
\newcommand{\ReorderLossSlopeCI}{\ensuremath{[0.58, 0.74]}}
\newcommand{\ReorderLossBoth}{\ensuremath{4}}
\newcommand{\ReorderLogitSlope}{\ensuremath{1.08}}
\newcommand{\ReorderLogitSlopeCI}{\ensuremath{[1.00, 1.16]}}
\newcommand{\ReorderLogitBoth}{\ensuremath{5}}
\newcommand{\ReorderLossLargePairs}{\ensuremath{18}}
\newcommand{\ReorderHighShareModels}{\ensuremath{8}}
\newcommand{\ReorderHighShareLoss}{\ensuremath{0.57}}
\newcommand{\ReorderHighShareLogit}{\ensuremath{0.997}}
\newcommand{\WeightSwapLateDistance}{\ensuremath{0.29}}
\newcommand{\WeightSwapLateDistanceCI}{\ensuremath{[0.16, 0.47]}}
\newcommand{\WeightSwapLateCloser}{\ensuremath{27}}
\newcommand{\WeightNoiseLateDistance}{\ensuremath{0.95}}
\newcommand{\WeightNoiseLateDistanceCI}{\ensuremath{[0.90, 1.00]}}
\newcommand{\WeightNoiseLateCloser}{\ensuremath{15}}
\newcommand{\WeightSwapEarlyDistance}{\ensuremath{0.60}}
\newcommand{\WeightSwapEarlyDistanceCI}{\ensuremath{[0.42, 0.84]}}
\newcommand{\WeightNoiseEarlyDistance}{\ensuremath{0.89}}
\newcommand{\WeightNoiseEarlyDistanceCI}{\ensuremath{[0.70, 1.07]}}
\newcommand{\WeightSwapLateRmsToDonor}{\ensuremath{0.076}}
\newcommand{\WeightDonorGapRms}{\ensuremath{0.266}}
\newcommand{\SwapUpstreamKeepPooledShort}{\ensuremath{1.00}}
\newcommand{\FunctionalSetAblRShort}{\ensuremath{0.89}}
\newcommand{\TwelveBatchRatioShort}{\ensuremath{0.75}}
\newcommand{\PublicDataOrderSDShort}{\ensuremath{0.06}}
\newcommand{\TwelveOrderSDShort}{\ensuremath{0.29}}
\newcommand{\TwelveSwapCardRatioShort}{\ensuremath{0.44}}
\newcommand{\GridScreenedHighPoneShort}{\ensuremath{0.14}}
\newcommand{\GridScreenedLowPtwoShort}{\ensuremath{0.07}}
\newcommand{\FunctionalSetDlaRShort}{\ensuremath{0.96}}
\newcommand{\WeightSwapLateRmsToDonorShort}{\ensuremath{0.08}}
\newcommand{\WeightDonorGapRmsShort}{\ensuremath{0.27}}